\pdfoutput=1
\documentclass[9pt,twocolumn]{extarticle}
\usepackage[a4paper,top=17mm,bottom=18mm,left=15mm,right=15mm,columnsep=6mm]{geometry}
\usepackage[T1]{fontenc}\usepackage{amsmath,amssymb}\usepackage{newtxtext}\usepackage{newtxmath}
\usepackage[scaled=0.92]{helvet}
\usepackage{graphicx}\usepackage{xcolor}\usepackage{booktabs,array}\usepackage{placeins}
\usepackage[superscript,biblabel]{cite}
\usepackage[hidelinks]{hyperref}\usepackage{CJKutf8}
\usepackage{caption}\DeclareCaptionLabelSeparator{pipe}{ $|$ }
\usepackage{titlesec}
\titleformat{\section}{\sffamily\bfseries\fontsize{11}{13}\selectfont}{}{0pt}{}
\titlespacing*{\section}{0pt}{9pt}{3pt}
\titleformat{\subsection}{\sffamily\bfseries\fontsize{9}{11}\selectfont}{}{0pt}{}
\titlespacing*{\subsection}{0pt}{7pt}{2pt}
\renewcommand{\FloatBarrier}{}

\makeatletter
\renewenvironment{figure}[1][tp]{\@dblfloat{figure}[#1]}{\end@dblfloat}
\renewenvironment{table}[1][tp]{\@dblfloat{table}[#1]}{\end@dblfloat}
\renewcommand\@biblabel[1]{#1.}
\makeatother
\newcommand{\hd}[1]{#1}\newcolumntype{G}{c}\newcommand{\topline}{\toprule}\newcommand{\botline}{\bottomrule}
\usepackage{alltt}
\begin{document}
\twocolumn[{%
\noindent{\sffamily\footnotesize\bfseries Article}\par\vspace{5mm}
\noindent{\sffamily\bfseries\fontsize{17.5}{21}\selectfont KQE-FM: a training-free quantum foundation model for reproducible single-cell discovery\par}\vspace{4mm}
\noindent{\sffamily\fontsize{10}{12}\selectfont Henry Han}\par\vspace{1mm}
\noindent{\sffamily\scriptsize Data Science and AI Innovation Laboratory, Baylor University, Waco, Texas, USA.\quad e-mail: Henry\_Han@baylor.edu}\par\vspace{5mm}
\noindent\begin{minipage}{\textwidth}\bfseries\fontsize{9.5}{12.2}\selectfont Single-cell foundation models are pretrained on millions of cells, yet their reproducibility remains largely untested. Here we show that a foundation model for cells need not be trained at scale and should not be judged by accuracy alone. We introduce KQE-FM, a training-free quantum foundation model built from a single exact decomposition of 2,990,000 cells across 13 atlases and paired with an entanglement-free quantum encoding. When run twice on three new atlases, trained models gave inconsistent results: with Universal Cell Embeddings (UCE), 87.5\% of brain nuclei lost all 15 of their nearest neighbors. In contrast, KQE-FM produced identical neighbors, clusters and markers, while achieving the highest zero-shot accuracy across all three atlases (adjusted mutual information 0.81 to 0.95). It also outperformed a trained classifier in cell-label transfer, retained its accuracy on a brain atlas using just 5\% of sequencing reads, and kept cell types well separated despite outliers.\end{minipage}\par\vspace{6mm}
}]

\textit{Foundation models for cells.} Single-cell atlases now span tens of millions of cells across human tissues \cite{regev2017,cellxgene2025}, and foundation models \cite{bommasani2021} aim to distill this corpus into a single representation for any new dataset. Models such as Geneformer \cite{theodoris2023}, scGPT \cite{cui2024} and Universal Cell Embeddings (UCE) \cite{rosen2026} are pretrained on millions to tens of millions of cells and then applied without further training (zero-shot). UCE, for instance, was trained on 36 million cells across eight species and can embed tissues and species absent from its training data \cite{rosen2026}.

\textit{The same data, a different answer.} A foundation model is useful to biology only if its results are reproducible, yet current single-cell models do not guarantee this. Downstream discoveries, such as cell types, marker genes and drug targets, depend on the clusters and neighborhoods a model produces. When rerunning the same model on the same data alters those outputs, findings can neither be followed up nor compared across laboratories. As these models are increasingly applied to tens of millions of cells \cite{rosen2026}, this instability becomes a pressing problem.

In two leading models, this variability is built into the design: they randomly sample a cell's genes every time it is read. scGPT samples 1,200 genes per cell \cite{cui2024}, while UCE samples 1,024 genes with replacement (weighted by expression) and shuffles chromosome order at every inference \cite{rosen2026}. On a brain atlas of 888,263 nuclei, three independent scGPT runs yielded adjusted mutual information (AMI) scores ranging from 0.777 to 0.827, and the partitions from the first two runs agreed at an adjusted Rand index (ARI) \cite{hubert1985} of only 0.63 \cite{han2026kqe2}.

Beyond instability, training imposes two further costs. First is compute: UCE required 40 days of training on 24 graphics processors \cite{rosen2023preprint}. Second is data exposure: pretraining corpora often overlap with the public atlases used for evaluation \cite{cui2024,cellxgene2025,ali2026}. Meanwhile, independent benchmarks show that simple linear baselines remain competitive with trained transformers in zero-shot settings \cite{kedzierska2025,pca2024}. Together, these observations raise a direct question: can a foundation model for cells be exact, reproducible and accurate without training?

\textit{Our idea.} Instead of training a foundation model, we compute it. Here we introduce KQE-FM (the kernel quantum encoding foundation model), a training-free model in which every output is computed exactly, ensuring that identical inputs always yield identical outputs. We fit KQE-FM once on a public reference of human atlases via an exact singular value decomposition of the whole transcriptome, then freeze it. Cells are read out through the entanglement-free quantum encoding of KQE-2 \cite{han2026kqe2}; however, whereas KQE-2 must be refitted to each new atlas, KQE-FM is applied directly to new atlases without refitting, turning the encoding into a foundation model. Each cell is mapped to a product state of 132 qubits, and every quantity, from single-cell features to pairwise cell fidelity, is computed in closed form. To our knowledge, KQE-FM is both the first training-free quantum foundation model and the first quantum foundation model for single-cell biology (Supplementary Table 1 compares it with existing quantum and training-free representations \cite{romero2025,zhukas2025,zhuang2025,souza2026}).

\textit{This study.} We built KQE-FM and benchmarked it against trained models on six atlases outside its reference. Three design choices define our approach. First, the model is computed rather than trained: a single exact decomposition of 2,990,000 reference cells produces a frozen file of roughly eight million numbers. Second, it is fully deterministic: no randomness enters cell representations or neighborhoods, and fixed seeds control every generator. Every rerun therefore returns identical neighbors, clusters and markers. Third, runs are compared directly: every model is run twice on the same data and evaluated on per-nucleus neighbors, clusters and markers of the rarest cell types.

\begin{figure}[!tp]
\centering
\includegraphics[width=\textwidth,height=0.9\textheight,keepaspectratio]{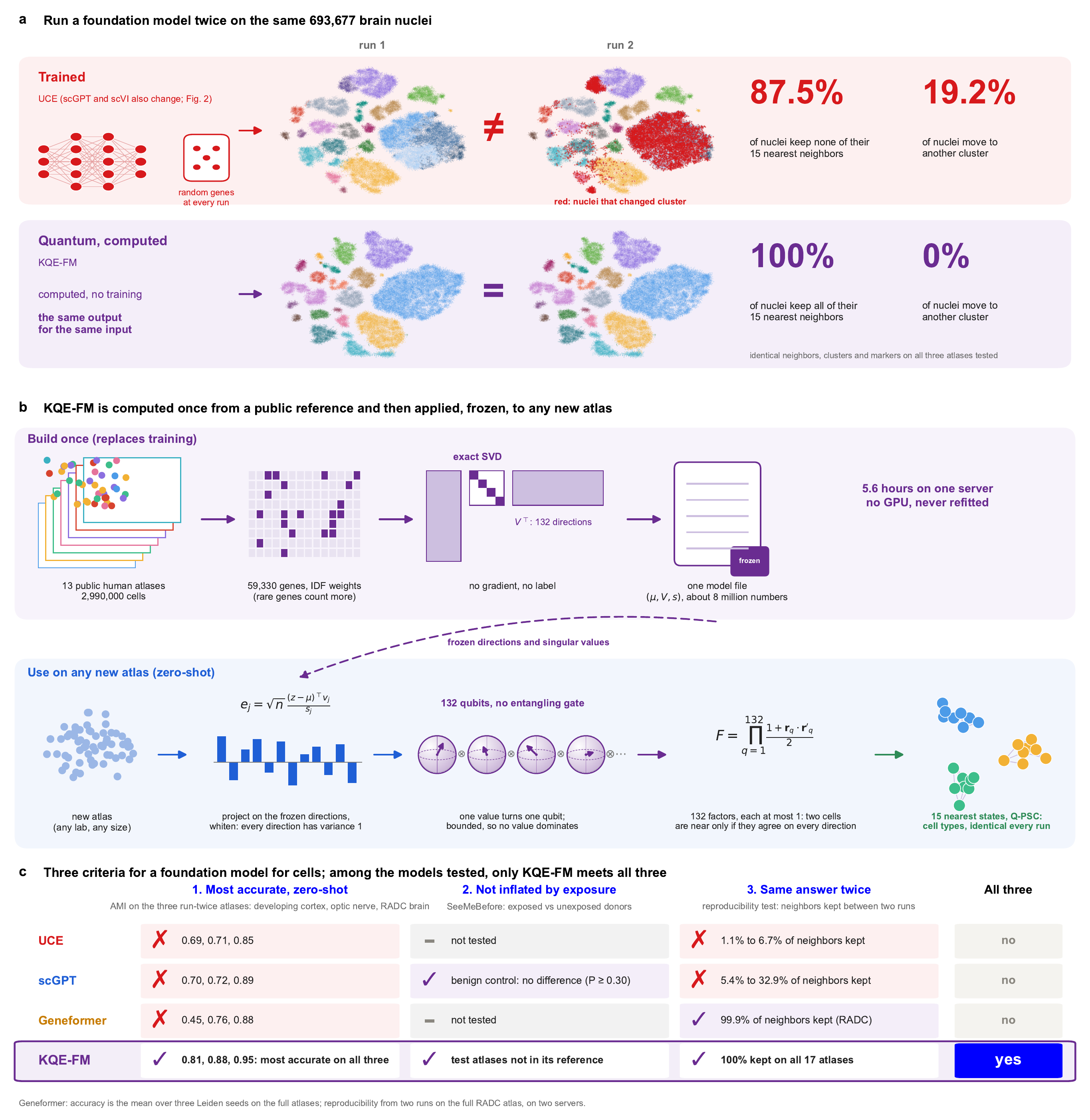}
\caption{\textbf{A trained foundation model changes its answer between runs; the quantum foundation model KQE-FM does not.} \textbf{a}, UCE and KQE-FM, each run twice on the same 693,677 brain nuclei of the Rush Alzheimer's Disease Center (RADC) atlas. Maps: SR-tSNE maps \cite{han2026srtsne} of 50,000 nuclei, colored by cluster. For UCE, the second run is drawn on the positions of the first; red, nuclei whose cluster changed. Numbers refer to all nuclei, with exact 15 nearest neighbors. \textbf{b}, How KQE-FM is built and used. Top, built once: 2,990,000 cells of 13 public human atlases are mapped to 59,330 genes, and an exact singular value decomposition gives 132 frozen directions. No gradient or label is used. Bottom, applied zero-shot to a new atlas: each cell is projected onto the frozen directions (Eq.~\ref{eq:proj}), and each of the 132 scores turns one qubit (Eq.~\ref{eq:enc}). Two cells are compared by the fidelity of their quantum states, and quantum precision shrinkage clustering (Q-PSC) partitions the graph of the 15 nearest states. Icons are drawings. \textbf{c}, Three criteria for a foundation model for cells; KQE-FM is the only model that meets all three. Accuracy: zero-shot AMI on the three atlases on which all of these models were run (Supplementary Fig.~1a; Geneformer, Methods); a model passes if it is the most accurate on all three. Exposure: SeeMeBefore (Methods). Reproducibility: mean share of its 15 nearest neighbors that a cell keeps between two runs; a model passes if this share is at least half (Fig.~\ref{fig:repro}j; ranges in the Discussion).}
\label{fig:flow}
\end{figure}

This framework evaluates a single-cell foundation model on three criteria: zero-shot accuracy on new atlases, resistance to score inflation from pretraining exposure and reproducibility (returning the same answer twice). To test exposure, we introduce SeeMeBefore, which measures both label exposure (malignant leakage) and expression-only exposure (benign leakage) under controlled splits where exposure is known by construction. Among all tested models, only KQE-FM satisfies all three criteria (Fig.~\ref{fig:flow}c). Both scGPT and UCE vary between runs, whereas Geneformer retains 99.9\% of its neighbors but is less accurate.

\textit{What's new.} This study makes two main contributions. First, KQE-FM provides a reusable quantum representation of cells that is fitted once and applied across atlases. Prior reusable quantum representations were trained on peptides rather than cells \cite{zhuang2025}. Instead, KQE-FM uses an exact decomposition to fit and freeze a single shared reference across 13 real single-cell atlases. Cells from any new atlas enter the same coordinate system and are compared via quantum-state fidelity. To our knowledge, no earlier model combines these steps. Because every step is computed exactly, KQE-FM returns identical neighbors, clusters and markers on every run. This stability provides a fixed reference point for measuring the run-to-run variability of trained models.

Model comparisons are fair only if no model benefits from having seen the test data. This motivates our second contribution: SeeMeBefore, which quantifies how much a model gains from prior exposure to test donors. Earlier work compared performance with and without overlap between pretraining and test data \cite{kedzierska2025}, or audited overlap via data fingerprints and membership inference \cite{ali2026}. SeeMeBefore instead expresses exposure directly as a score advantage in percentage points. For each donor and cell type, it computes a model's gain over scanpy \cite{wolf2018} or scVI \cite{lopez2018} in the share of same-type neighbors. It then compares this gain between exposed and unexposed donors and averages equally across cell types. We tested this on a heart atlas \cite{reichart2022} with randomly selected exposed donors. Fine-tuning scGPT on exposed donors' labels yielded an extra gain of 4.5 percentage points over scanpy and 4.9 over scVI (means of five random splits; $P = 0.0005$ each). In contrast, fine-tuning on expression profiles alone yielded $-0.1$ and 0.3 points.

Together, these contributions show that a foundation model for cells can be computed in hours on a single server rather than trained for weeks on graphics processors. They also show that reproducibility and evaluation fairness can be tested rather than assumed. To our knowledge, no single-cell foundation model has been built this way.

\subsection*{A training-free quantum foundation model}
To build a foundation model that always returns the same output for the same input, we replaced training with exact computation. The model operates in two phases (Fig.~\ref{fig:flow}b). In the build phase, we sample cells from 13 public human atlases covering blood, bone marrow, brain, gut, heart, lung, ovary, retina and thymus (Extended Data Fig.~1). We map their genes to a shared set of Ensembl identifiers. Following KQE-2, we weight the log-transformed counts by inverse document frequency and scale each cell to unit length (Methods, Eq.~\ref{eq:prep}). An exact singular value decomposition of the centered reference then extracts the 132 leading directions. We store the resulting mean, gene loadings, singular values and weights, and never refit them.

In the use phase, a new atlas is mapped to the same genes and preprocessed using the reference weights. Each cell is then projected onto the frozen directions and whitened with the reference singular values (Eq.~\ref{eq:proj}). Next, its 132 scores are encoded into 22 blocks of six qubits without entangling gates (Eq.~\ref{eq:enc}). Finally, cells are clustered using quantum precision shrinkage clustering (Q-PSC) \cite{han2026kqe2} based on the fidelity of their quantum states (Methods). Together, the frozen directions, quantum encoding and Q-PSC define KQE-FM.

The projection, encoding and neighbor search involve no randomness. Only reference-cell sampling and the Leiden step \cite{traag2019} of Q-PSC use a random generator, both governed by a fixed seed built into the model. In total, the reference comprises 2,990,000 cells and 59,330 genes, with 8.1 billion nonzero entries. The choice of reference cells matters little. We rebuilt the model four times from other reference samples (seeds 1 to 4) and compared each rebuild with KQE-FM on three full atlases (RADC, optic nerve and developing cortex; 2.3 million cells). Cells kept 91.4\% to 94.3\% of their 15 nearest neighbors on average, and no cell lost all of them in any of the 12 comparisons. On RADC and the optic nerve, Q-PSC on the rebuilt models agreed with Q-PSC on KQE-FM at an ARI of 0.990 to 0.998 and 0.935 to 0.970, and the AMI with the annotation was 0.954 to 0.965 and 0.871 to 0.885.

\subsection*{Principle of the quantum foundation model}
Four properties allow KQE-FM to replace training with a single computation. \textit{First is an exact, shared coordinate system.} The 132 leading singular value decomposition directions provide the optimal rank-132 linear summary of the reference in the least-squares sense \cite{eckart1936}. This optimum is computed directly and exactly, rather than approximated by gradient descent. Because the reference spans 13 atlases and nine tissues, these directions capture major axes of expression variation across tissues. Projecting a new cell onto them places it in the same coordinate space as every reference cell. Whitening divides each direction by its reference singular value, giving every direction unit variance. A weak direction marking a rare cell type therefore carries the same weight as a strong one.

\textit{Second is a quantum encoding that requires agreement across every direction.} Each whitened score $x$ sets the rotation angles on its own qubit (Eq.~\ref{eq:enc}). Its Bloch vector $\mathbf{r}(x)$ represents the qubit state as a point on the unit sphere. Because $\mathbf{r}(x)$ is a bounded trigonometric function of $x$, no extreme value can dominate a cell. Two cells are compared by their quantum-state fidelity, $F = \prod_{q=1}^{132} (1 + \mathbf{r}_q \cdot \mathbf{r}'_q)/2$, which multiplies 132 factors between 0 and 1. Here, $\mathbf{r}_q$ and $\mathbf{r}'_q$ are the Bloch vectors of the two cells on qubit $q$. Two cells are therefore close only when they agree on every direction. Equivalently, $-\log F = \sum_{q=1}^{132} -\log\big((1 + \mathbf{r}_q \cdot \mathbf{r}'_q)/2\big)$ sums one term per direction, ensuring that all 132 directions contribute to every comparison. Each feature is the expectation of a Pauli observable on a 132-qubit product state, and the same circuit runs on superconducting processors \cite{han2026kqe2}.

Proposition~1 (Methods) explains why a bounded encoding matters for imbalanced atlases. Under Euclidean distance, a single extreme value can dictate a cell's neighbors, biasing results toward abundant cell types. Under quantum encoding, every score enters through a bounded rotation, limiting how much any single value can shift the distance between two Bloch vectors. The outlier test below directly evaluates neighbor stability under fidelity.

\textit{Third is exactness at every step.} Every operation, from reference-cell sampling to clustering, is deterministic (Methods). The entanglement-free encoding is the key. Without entangling gates, each cell is a product state, so its Bloch vectors and fidelities have closed forms and are computed exactly on a single server, with no measurement sampling. KQE-2 proved that removing entanglement is necessary and sufficient to bound single-qubit feature variance locally, and showed that removing it preserved accuracy \cite{han2026kqe2}. Identical inputs therefore yield identical states, graphs and clusters on every run, a guarantee that trained models lack.

\textit{Fourth is transfer to new tissues.} Different tissues share core expression programs, including those of immune, vascular, stromal, glial and neuronal cells. Because the reference covers nine tissues, cell-type differences in a new atlas largely lie within the span of the frozen directions.

We measured this span directly, and zero-shot accuracy followed it (Methods). We compared the frozen directions against the 132 leading directions of each test atlas. The frozen directions captured 95\% of between-type variance in the Rush Alzheimer's Disease Center (RADC) brain atlas \cite{lee2024radc}, 85\% in the Siletti atlas of non-neuronal brain cells \cite{siletti2023} and 73\% in the optic nerve \cite{opticnerve2025}. They captured 69\% in the developing cortex \cite{velmeshev2023}, 57\% in Tabula Sapiens \cite{tabula2022} and 28\% in the fetal atlas \cite{cao2020}. Ranking the six atlases by this captured variance matched their zero-shot accuracy ranking (Spearman $\rho = 0.94$, exact $P = 0.017$). The share of the total variance, which requires no labels, gave nearly the same ranking ($\rho = 0.89$, $P = 0.033$). A reference thus transfers to a new tissue to the extent that it spans between-type differences. Users can check this label-free variance share on any new atlas before clustering.

Two rebuilt references followed this rule. Removing the two PsychAD brain atlases \cite{lee2024radc} reduced the RADC share from 95\% to 82\%. The optic nerve shares 57 of its 83 donors with the reference retina atlas. Removing that retina atlas dropped the share from 73\% to 47\% and zero-shot AMI from 0.879 to 0.776, still outperforming every trained model (scVI 0.769, scGPT 0.721, UCE 0.713).

\FloatBarrier
\subsection*{Test atlases outside the reference}
We tested these properties on six atlases outside the KQE-FM reference (Extended Data Fig.~2; Supplementary Table 2). Because the reference is listed in full, KQE-FM's exposure is completely known. We evaluated KQE-FM, scGPT, scVI and scanpy on all six atlases, and UCE and Geneformer on three.

For trained models, we measured exposure effects using SeeMeBefore, a donor-level test within a single atlas (Methods). For deterministic models like KQE-FM, the outcome of SeeMeBefore is identical on every run; for models that sample genes at inference, it can vary (Methods). SeeMeBefore detects exposure whenever it inflates a model's score. In our tests, expression-only exposure left scGPT's score unchanged, whereas label exposure raised it. Specifically, we fine-tuned scGPT on cell-state labels from exposed donors in the heart atlas \cite{reichart2022} to simulate malignant leakage. On the cells it was fine-tuned on, scGPT gained 4.5 percentage points over scanpy and 4.9 over scVI relative to unexposed donors (means of five random splits; $P = 0.0005$ each). In contrast, fine-tuning on expression profiles without labels (benign leakage) yielded only $-0.1$ and 0.3 points (Extended Data Fig.~3; Methods). The next sections compare these models on reproducibility and accuracy.

\subsection*{Trained models change between runs}
\begin{figure}[p]
\centering
\includegraphics[width=\textwidth,height=0.74\textheight,keepaspectratio]{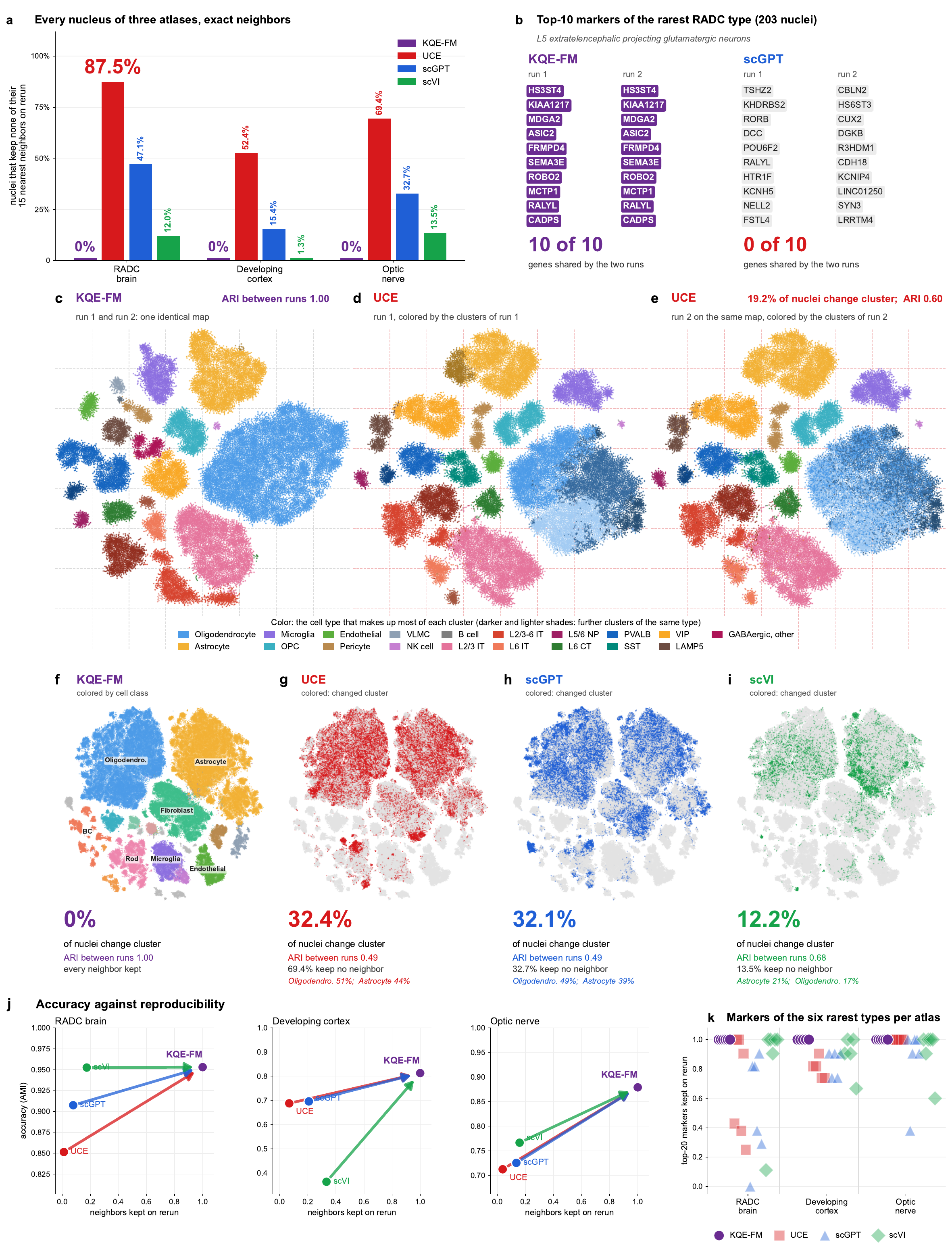}
\caption{\textbf{Trained transformer foundation models change their answer between runs; KQE-FM does not.} Each model was run twice on the same atlas with the same settings. \textbf{a}, Share of nuclei that keep none of their 15 exact nearest neighbors between two runs: 87.5\% with UCE on RADC, and none with KQE-FM on any atlas. Atlases: RADC brain (n = 693,677 nuclei), developing cortex (n = 693,544) and optic nerve (n = 959,629). \textbf{b}, Top 10 marker genes (Wilcoxon) of the cluster that matches the rarest RADC type, L5 extratelencephalic projecting glutamatergic neurons (203 nuclei), in the two runs. Filled, gene in both lists. \textbf{c}--\textbf{e}, SR-tSNE maps \cite{han2026srtsne} of 50,000 RADC nuclei: KQE-FM, whose two runs give one identical map (\textbf{c}), the first UCE run (\textbf{d}), and the second UCE run on the same positions (\textbf{e}). A change of color between \textbf{d} and \textbf{e} is a change of cluster; 19.2\% of the 693,677 nuclei change cluster. Each cluster has the color of the annotated cell type that makes up most of it. \textbf{f}--\textbf{i}, Optic nerve atlas (150,000 of 959,629 nuclei) on one SR-tSNE map: KQE-FM colored by annotated cell class (\textbf{f}); UCE (\textbf{g}), scGPT (\textbf{h}) and scVI (\textbf{i}) colored where a nucleus changes cluster between runs. Large numbers: share of all nuclei that change cluster. \textbf{j}, Accuracy (AMI, mean of the two runs; developing cortex, the five-cluster protocol of Supplementary Fig.~1a) against the mean share of the 15 nearest neighbors kept between runs. One point per model and atlas; arrows point to KQE-FM. \textbf{k}, Overlap (Jaccard) of the top 20 marker genes of the two runs, for the six rarest annotated types with at least 200 nuclei in each atlas. KQE-FM solid, other models translucent.}
\label{fig:repro}
\end{figure}

Unlike KQE-FM, the trained models UCE, scGPT and scVI failed to return the same answer on identical data. We ran each model twice on the same input using released code and default settings, training scVI twice with different seeds. We then compared per-nucleus neighbors, clusters and markers of the rarest cell types (Fig.~\ref{fig:repro}). Both scGPT and UCE introduce randomness at inference by sampling a subset of each cell's genes. Specifically, scGPT samples 1,200 genes, whereas UCE samples 1,024 genes weighted by expression with replacement \cite{cui2024,rosen2026}. We ran UCE twice on the RADC brain atlas using identical inputs, settings and released four-layer weights. Across the 693,677 nuclei, individual embedding coordinates differed by up to 0.14 between runs. Clustered identically, the two partitions agreed at ARIs of 0.64, 0.58 and 0.61 across Leiden seeds 0, 1 and 2. Yet their AMI against the annotation remained stable between 0.85 and 0.87.

Behind this stable score, almost every nucleus changed its neighborhood: on average, only 1.1\% of the 15 nearest neighbors of a nucleus matched across runs. In fact, 87.5\% of the 693,677 nuclei lost all 15 exact nearest neighbors from the first run. Between the two UCE runs, 19.2\% of nuclei also switched clusters (Fig.~\ref{fig:repro}c--e). Similar instability occurred to a lesser degree for scGPT (47\% lost all neighbors) and scVI (12\%), whereas KQE-FM preserved every neighbor. Across three scGPT runs, partitions agreed at ARIs of 0.66 to 0.86 on RADC (mean 0.74) and 0.54 to 0.63 on Siletti (mean 0.60). Thus, trained transformer models can maintain stable overall scores even as cell neighborhoods and cluster assignments shift.

Neighborhoods also shifted on the developing cortex. Two UCE runs differed by up to 0.11 per coordinate and retained only 6.7\% of the 15 nearest neighbors of a cell, even though their partitions agreed at an ARI of 0.98.

On the optic nerve, the partitions themselves diverged. Two UCE runs agreed at an ARI of only 0.49, matching scGPT (ARI 0.49), whereas KQE-FM produced identical partitions (ARI 1). Across the 959,629 optic nerve nuclei, 32.4\% switched clusters with UCE, 32.1\% with scGPT and 12.2\% with scVI, compared with none for KQE-FM (Fig.~\ref{fig:repro}f--i). These shifts concentrated in the largest cell classes, with roughly half of all oligodendrocytes changing clusters under both UCE and scGPT.

\textit{Rare cell types.} This instability directly affects rare-cell biology. The rarest RADC cell type with at least 200 nuclei is L5 extratelencephalic projecting glutamatergic neurons (203 nuclei). Between two scGPT runs, the top 20 marker genes for the matching cluster shared no genes (Jaccard 0). Any study following up markers from the first run would test genes absent from the second. Across the six rarest RADC types, marker-list overlap between runs ranged from 0 to 0.90 for scGPT, 0.25 to 1 for UCE and 0.11 to 1 for scVI. For KQE-FM, marker lists were identical for every cell type (Fig.~\ref{fig:repro}). A stable summary score can mask this instability, as two runs can achieve the same AMI while assigning different cells to each cluster \cite{han2026kqe2}. Across all three atlases, every trained model lost neighbors between runs, whereas KQE-FM preserved every neighbor and returned identical partitions and markers.

\FloatBarrier
\subsection*{Run-to-run variability at atlas scale}
\begin{figure}[!tp]
\centering
\includegraphics[width=\textwidth,height=0.9\textheight,keepaspectratio]{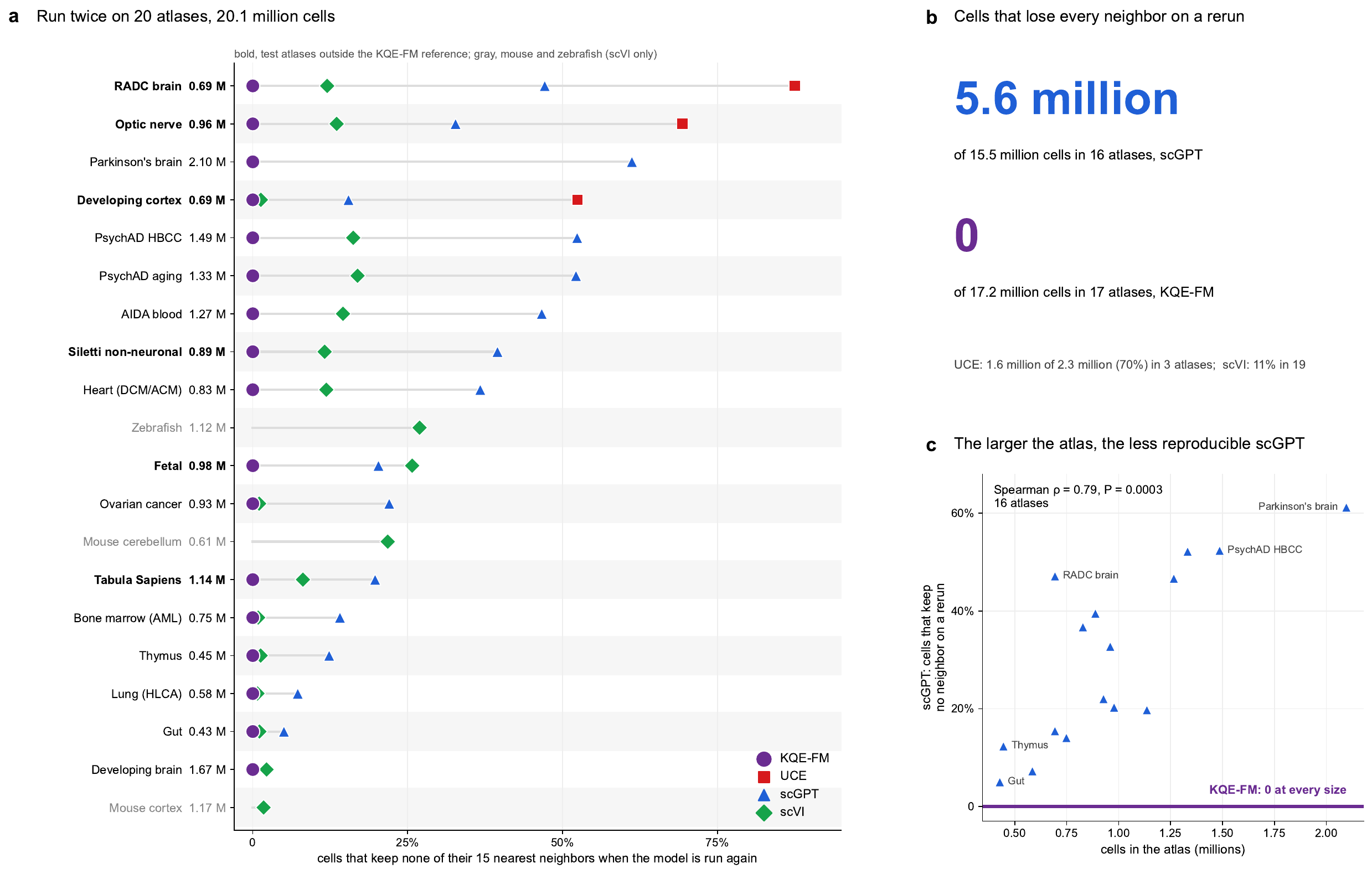}
\caption{\textbf{Trained foundation models change their neighbors on every atlas; KQE-FM changes none.} With scGPT, 5.6 of 15.5 million cells keep none of their 15 nearest neighbors, with UCE 1.6 of 2.3 million, with scVI 11\%, and with KQE-FM none of 17.2 million. \textbf{a}, Share of cells that keep none of their 15 nearest neighbors between two runs of the same model on the same atlas (exact 15 nearest neighbors over every cell). The runs are scGPT runs 1 and 2, scVI seeds 0 and 1, UCE runs 1 and 2, and KQE-FM computed twice. Twenty atlases, 20.1 million cells; number of cells after each name. Bold, test atlases outside the KQE-FM reference; gray, mouse and zebrafish, scored for scVI only. A model is shown where two runs exist. \textbf{b}, All cells of the atlases on which each model was run twice, summed: the number of cells that keep none of their 15 nearest neighbors. \textbf{c}, Share of cells that keep no neighbor under scGPT against the number of cells of the atlas (16 atlases); Spearman rank correlation.}
\label{fig:scale}
\end{figure}

Run-to-run instability holds across atlases, not just in isolated cases. We repeated the neighbor comparison across the 20 atlases (20.1 million cells) for which two runs of a model were available. These span 11 of the 13 KQE-FM reference atlases, all six test atlases and three non-human atlases (Fig.~\ref{fig:scale}). The non-human datasets cover the mouse cortex \cite{yao2021cortex}, mouse cerebellum \cite{kozareva2021cereb} and zebrafish embryo \cite{duran2025}. Every trained model lost neighbors on every atlas. Across 16 atlases, 5.6 million of 15.5 million cells (36\%) lost all 15 nearest neighbors between two scGPT runs. This share ranged from 5.0\% on the gut atlas to 61.2\% on the Parkinson's disease brain atlas. Under UCE, 1.6 million of 2.3 million cells (70\%) across three atlases lost all 15 neighbors. Under scVI, 11\% of 18.0 million cells across 19 atlases lost all neighbors. In contrast, KQE-FM preserved every neighbor across all 17.2 million cells in 17 atlases.

Moreover, neighbor loss scaled with atlas size. Larger atlases had a higher share of cells losing all neighbors under scGPT (Spearman $\rho = 0.79$, $P = 3 \times 10^{-4}$, 16 atlases). Consequently, scGPT is least reproducible on the million-cell atlases that foundation models are built to analyze.

\FloatBarrier
\subsection*{Zero-shot clustering of six atlases outside the reference}
\begin{figure}[!tp]
\centering
\includegraphics[width=\textwidth,height=0.9\textheight,keepaspectratio]{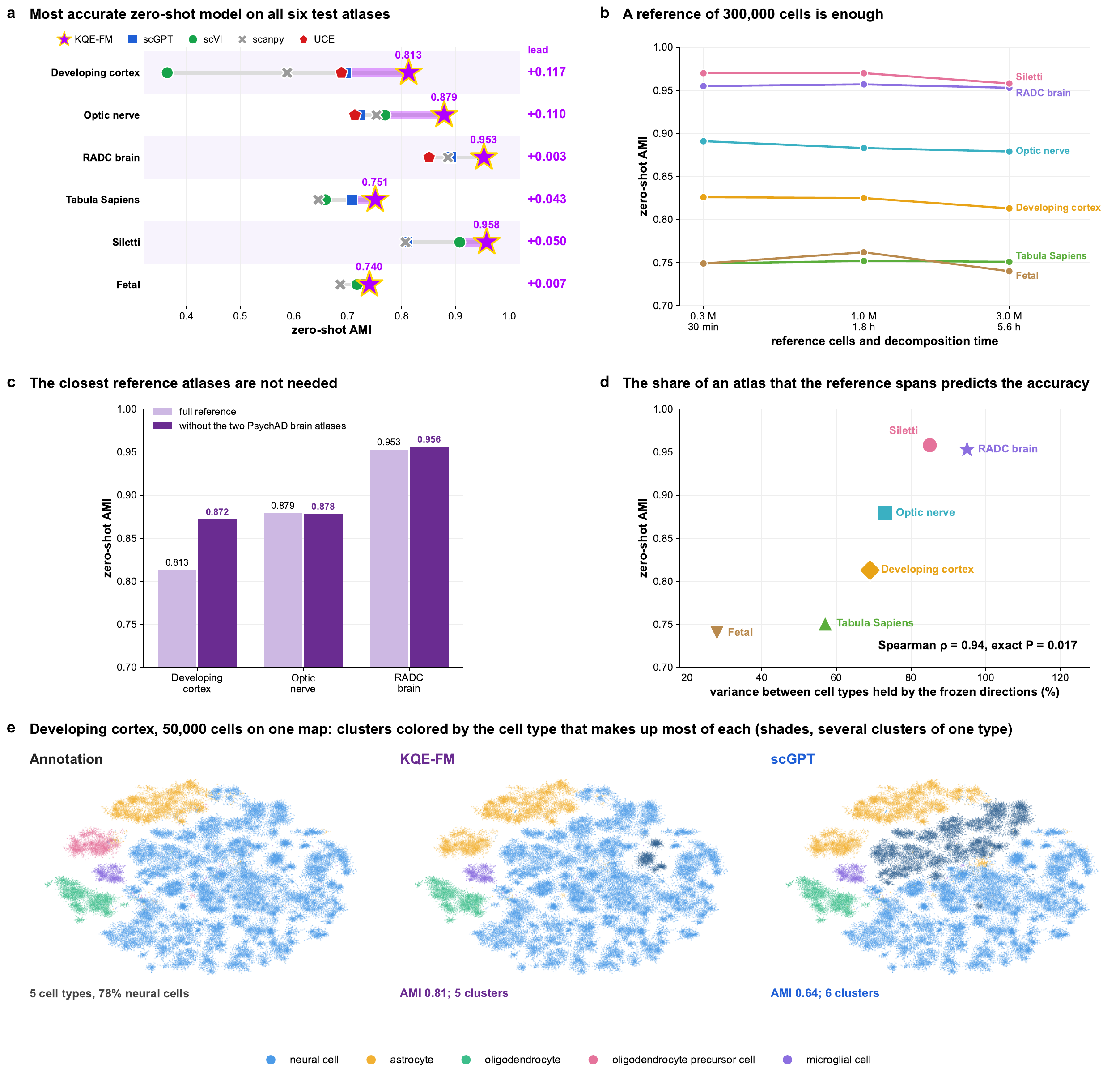}
\caption{\textbf{KQE-FM is the most accurate zero-shot model, needs neither a large reference nor the atlases closest to the test atlas, and its accuracy follows the share of an atlas that the reference spans.} \textbf{a}, Zero-shot AMI of every model on each test atlas: KQE-FM (Q-PSC; stars), scGPT, scVI, scanpy, and UCE where it was run (values of Supplementary Fig.~1a). Right, the margin of KQE-FM over the best other method. The margin is positive on all six atlases, from 0.003 to 0.117. \textbf{b}, Zero-shot AMI of KQE-FM built from 299,000, 1,001,000 and 2,990,000 reference cells drawn from the same 13 atlases, with the time of the exact decomposition on one server (Supplementary Fig.~1b). \textbf{c}, Zero-shot AMI with the full reference and with the two PsychAD brain atlases (460,000 cells) removed. \textbf{d}, Zero-shot AMI of KQE-FM against the share of the variance between the annotated types of each test atlas that the frozen directions hold (Spearman $\rho = 0.94$, exact $P = 0.017$; Methods). \textbf{e}, Developing cortex, 50,000 cells on one SR-tSNE map of the quantum features of KQE-FM \cite{han2026srtsne}. Cells are colored by the annotation (left), by the clusters of KQE-FM (Q-PSC, middle) and by the clusters of scGPT (right; first run, Leiden with the resolution search of ref.~\cite{han2026kqe2}, which returned six clusters). Each cluster takes the color of the annotated type that makes up most of it, and further clusters of the same type take darker shades. AMI on these 50,000 cells.}
\label{fig:robust}
\end{figure}

Reproducibility did not come at the expense of accuracy: KQE-FM outperformed scGPT, scVI and scanpy on all six test atlases (Supplementary Fig.~1a; Fig.~\ref{fig:robust}a). We clustered each atlas at its annotated number of cell types and scored the resulting partitions against the annotations. On the developing cortex, KQE-FM reached an AMI of 0.813, ahead of scGPT at 0.696 (mean of three runs). On the optic nerve, it reached 0.879, compared with 0.769 for scVI and 0.721 for scGPT. On the RADC brain atlas, it reached 0.953, compared with 0.950 for scVI and 0.891 for scGPT. KQE-FM also outperformed per-atlas KQE-2 on four of the six atlases, showing that one frozen reference can surpass atlas-specific fits.

KQE-FM also outperformed UCE across all three atlases where UCE was evaluated. Using its released four-layer weights, UCE scored 0.688 on the developing cortex (mean of two runs), 0.713 on the optic nerve and 0.851 on RADC. In comparison, KQE-FM scored 0.813, 0.879 and 0.953 on the same atlases. Across all six atlases, KQE-FM's accuracy tracked the share of each atlas spanned by the reference (Fig.~\ref{fig:robust}d).

\subsection*{Training-free transfer learning}
This accuracy on new atlases stems from transfer learning. KQE-FM treats its reference of 13 atlases across nine tissues as a frozen knowledge base. The gene weights, mean and 132 directions computed once from this reference are applied directly to any new atlas without any training. While methods like Symphony \cite{kang2021} and ProjecTILs \cite{andreatta2021} also map cells onto fixed references without retraining, KQE-FM advances this approach in three ways. First, its multi-tissue reference lets a single frozen model serve diverse tissues. Second, its frozen directions can separate cell types in a new atlas better than directions fitted to that atlas alone. Third, the same frozen coordinates support clustering, label transfer and rare-cell discovery.

Transfer helped most on the developing cortex, where KQE-FM reached an AMI of 0.813 compared with 0.182 for atlas-specific KQE-2 (Supplementary Fig.~1a). When allowed eight clusters instead of the five annotated types, KQE-2 with Q-PSC reached 0.742. In this atlas, neural cells account for 78\% of all cells, so atlas-specific KQE-2 directions mainly capture variation within neural cells. Consequently, cell type explained less than 5\% of the variance in 121 of those 132 directions (mean 2.7\%; Methods). In contrast, KQE-FM's multi-tissue directions capture between-type differences across far more axes (mean 15.5\%; 33 directions above 20\%; Extended Data Fig.~4). After whitening, the cell types therefore remain well separated.

\subsection*{Robustness to the reference}
Transfer accuracy did not require a large reference; it depended on the reference fit rather than its size (Fig.~\ref{fig:robust}b; Supplementary Fig.~1b). We rebuilt the model using 299,000 and 1,001,000 cells drawn from the same 13 atlases. With just 299,000 cells, the model achieved AMIs of 0.955 on RADC, 0.891 on the optic nerve, 0.826 on the developing cortex and 0.970 on the Siletti atlas. These scores matched or exceeded those of the model built from 2,990,000 cells. Moreover, the decomposition took only 30 minutes instead of 5.6 hours.

Accuracy also held when we removed the reference atlases closest to the test tissue. Specifically, the reference includes two PsychAD brain atlases matching the tissue of the RADC test atlas. Removing both atlases (460,000 of the 2,990,000 reference cells) and rebuilding the model left accuracy intact (Fig.~\ref{fig:robust}c). The rebuilt model reached an AMI of 0.956 on RADC (compared with 0.953 with the full reference), 0.878 on the optic nerve and 0.872 on the developing cortex.

\subsection*{The quantum encoding under outliers and shallow sequencing}
\begin{figure}[p]
\centering
\includegraphics[width=\textwidth,height=0.84\textheight,keepaspectratio]{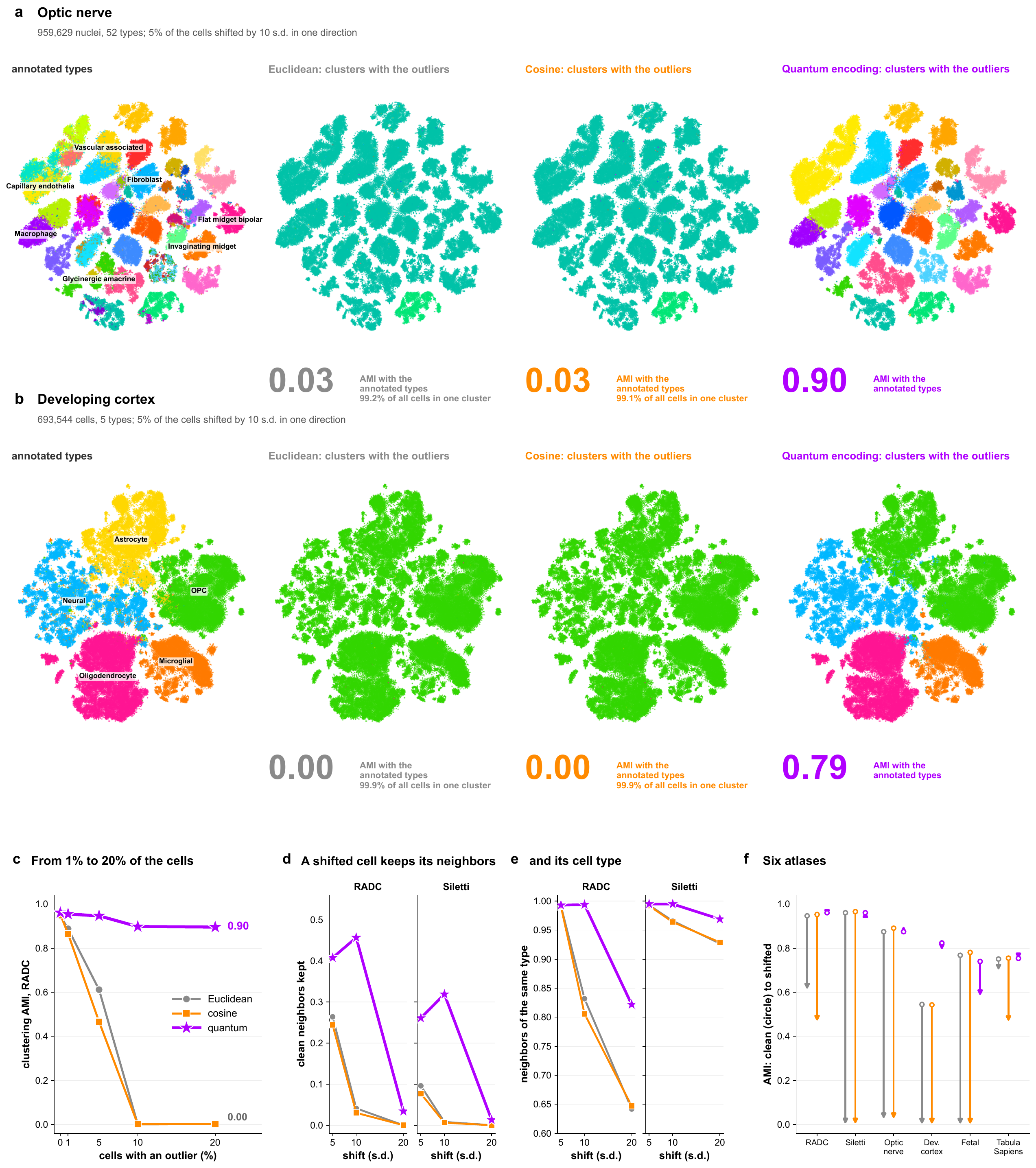}
\caption{\textbf{The quantum encoding keeps the clusters when cells carry outliers.} 5\% of the cells receive a shift of 10 standard deviations in one random direction of the frozen scores (seed 0). \textbf{a}, \textbf{b}, Optic nerve and developing cortex: SR-tSNE maps of about 120,000 cells. Cells are colored by annotated type (left) and by the clusters found on the shifted data with Euclidean distance, cosine distance and the quantum encoding. Each cluster has the color of the annotated type that makes up most of it. Euclidean and cosine distance put more than 99\% of the cells in one cluster (AMI 0.03 or less); the quantum encoding keeps the types (AMI 0.90 and 0.79). \textbf{c}, Clustering AMI on RADC against the share of cells with an outlier. \textbf{d}, \textbf{e}, Share of the 15 clean nearest neighbors that a shifted cell keeps, and share of its 15 nearest neighbors with the same annotated type, against the size of the shift. \textbf{f}, AMI on clean data (circle) and with outliers (arrow head) on six atlases.}
\label{fig:outlier}
\end{figure}

Using the same frozen directions, quantum encoding kept cell types separated despite outliers, whereas Euclidean and cosine distances failed. We introduced a technical outlier into 5\% of cells across all six test atlases by shifting one random frozen-score direction by 10 standard deviations. On RADC and Siletti, we also tested shifts of 5 and 20 standard deviations. We then clustered these identical scores using Euclidean distance, cosine distance or quantum-state fidelity under otherwise identical settings (Fig.~\ref{fig:outlier}; Supplementary Fig.~2; Methods).

Under a 10-standard-deviation shift, Euclidean clustering dropped from an AMI of 0.947 to 0.612 on RADC and from 0.961 to 0.001 on Siletti. Cosine clustering similarly dropped from 0.953 to 0.467 on RADC and from 0.966 to 0.001 on Siletti. In contrast, quantum encoding maintained AMIs of 0.947 and 0.968. On the optic nerve, developing cortex and fetal atlas, Euclidean and cosine clustering collapsed to 0.03 or lower, while quantum encoding retained 0.902, 0.791 and 0.583. On Tabula Sapiens, Euclidean clustering fell from 0.751 to 0.699 and cosine clustering from 0.755 to 0.466, whereas quantum encoding held at 0.750.

Quantum encoding also held steady as the share of shifted cells increased from 1\% to 20\% on RADC and Siletti. It maintained AMIs of 0.90 to 0.97, whereas Euclidean and cosine clustering collapsed to 0.00 once shifted cells reached 10\% (Fig.~\ref{fig:outlier}c,f). Among shifted RADC nuclei, 99.4\% of their 15 nearest neighbors matched their annotated type under quantum encoding, matching the unshifted baseline. By comparison, this share was 83.2\% under Euclidean distance and 80.6\% under cosine distance. As Proposition~1 states, a single extreme value cannot dictate a cell's neighbors when every score enters through a bounded rotation.

\textit{Shallow sequencing.} KQE-FM was also robust to shallow sequencing, maintaining its accuracy on RADC with just 5\% of the reads. We downsampled reads per nucleus in RADC and Siletti to 50\%, 20\%, 10\% and 5\%, then applied the frozen model without refitting (Supplementary Fig.~3a,b; Supplementary Table 3; Methods). At 5\% depth on RADC (656 reads per nucleus), KQE-FM retained an AMI of 0.943 (mean of three draws). In contrast, refitted scanpy scored 0.646, refitted scVI scored 0.721 and zero-shot scGPT scored 0.883. Under KQE-FM, 97.9\% of the 15 nearest neighbors of a nucleus matched its annotated type, compared with 80.7\% for scanpy, 78.4\% for scVI and 95.9\% for scGPT. On Siletti at 261 reads per nucleus, this share was 98.4\% for KQE-FM, versus 94.7\% for scanpy and 89.7\% for scVI. Because a frozen model requires neither gene selection nor refitting, it degrades little when reads are sparse.

Quantum encoding mattered most at the lowest read depths. On RADC frozen scores at 2\% depth (262 reads per nucleus), quantum-fidelity clustering reached an AMI of 0.868, compared with 0.797 for Euclidean distance. At 1\% depth (131 reads per nucleus), it reached 0.671 versus 0.444. When 5\% of nuclei in the 5\%-depth data also carried an outlier, quantum encoding held at 0.546 while Euclidean clustering collapsed to 0 (Supplementary Fig.~3c). Similarly, on atlas-specific KQE-2 scores for the developing cortex, Euclidean clustering collapsed to an AMI of 0.164, placing 90\% of cells into one cluster. Quantum-fidelity clustering on those same scores reached 0.724 (Supplementary Fig.~3d). Thus, quantum encoding is what keeps cell types separated under shallow sequencing and outliers.

\subsection*{Annotation transfer without training}
Even without training, KQE-FM transferred cell labels more accurately than a trained classifier. Beyond clustering, a foundation model should carry labels from a reference to a new atlas. We labeled each test cell by majority vote of its 15 nearest reference cells, ranked by quantum-state fidelity in KQE-FM's frozen coordinates (Methods). This reference contained 2,530,000 annotated cells from 11 atlases. No step involved training, and no test-atlas labels were used. We compared KQE-FM against CellTypist \cite{dominguez2022}, a logistic-regression classifier that we trained on the same 2,530,000 cells and labels. Predictions were scored using the Cell Ontology \cite{diehl2016}, counting exact matches as well as broader or narrower terms as correct.

We evaluated label transfer on the three test atlases whose tissues appear in the reference. KQE-FM correctly labeled 99.7\% of 693,677 RADC nuclei, 97.8\% of 888,263 Siletti nuclei and 93.2\% of 693,544 developing-cortex cells. By comparison, CellTypist labeled 99.3\%, 97.5\% and 92.5\% correctly (Extended Data Fig.~5; Supplementary Fig.~4a,b). Counting exact matches only, KQE-FM labeled 99.5\% of the RADC nuclei and 95.4\% of the Siletti nuclei correctly, against 98.8\% and 95.2\% for CellTypist. We also computed the type average, which weights every cell type equally so rare types count as much as abundant ones. On this metric, KQE-FM outperformed CellTypist across all three atlases: 0.972 versus 0.879 on RADC, 0.751 versus 0.737 on Siletti and 0.919 versus 0.757 on the developing cortex. Thus, a frozen, training-free model transferred cell labels more accurately than a classifier trained specifically for the task.

\FloatBarrier
\subsection*{Rare subpopulations of the optic nerve}
Beyond annotated cell types, KQE-FM found, without labels, a state of optic nerve head astrocytes previously reported by another laboratory. To search for cell states finer than expert annotations, we analyzed 813,508 nuclei from 67 donors profiled at Baylor College of Medicine. The remaining 16 donors from the atlas's second source were excluded from discovery, as they form the independent validation atlas below. On the Baylor nuclei, we built KQE-FM's exact 15-nearest-neighbor quantum-state graph (Methods) and partitioned it without labels into 140 clusters, roughly three per annotated type. Labels were used only afterward to evaluate these clusters.

These quantum states resolved finer structure than the expert annotations. We retained 96 candidate clusters meeting three size and purity criteria: at least 100 cells, at least 80\% from one annotated type and less than 20\% of that entire type. The atlas authors had also annotated 85 finer cell states \cite{opticnerve2025}. Of our 96 candidates, 82 matched none of those author states (best Jaccard below 0.2).

We then applied four strict filters. First, a candidate had to remain stable across three 80\% subsamples (best Jaccard at least 0.90). Second, it had to appear in at least five donors with five or more cells each, with no single donor contributing over 60\%. Third, it could not match scanpy clusters or any of the 85 author states (best Jaccard below 0.3 and 0.2, respectively). Fourth, it had to persist after removing the retina atlas from the reference (best Jaccard at least 0.80), as that atlas shares 57 of the 83 optic nerve donors.

Only one candidate passed all four filters: a WIF1-positive state within optic nerve head astrocytes (Supplementary Fig.~4c). It contains 5,537 cells across seven donors (each with at least five cells) and persists without the retina atlas (Jaccard 0.96). Among its cells, 75\% carry the author label of optic nerve head astrocytes, forming a distinct subset of that type (Jaccard 0.12). Partitioning all 83 donors identically recovered the same state, yielding 5,916 cells across 14 donors with five or more cells (Jaccard 0.96 on shared nuclei).

\begin{figure}[!tp]
\centering
\includegraphics[width=\textwidth,height=0.9\textheight,keepaspectratio]{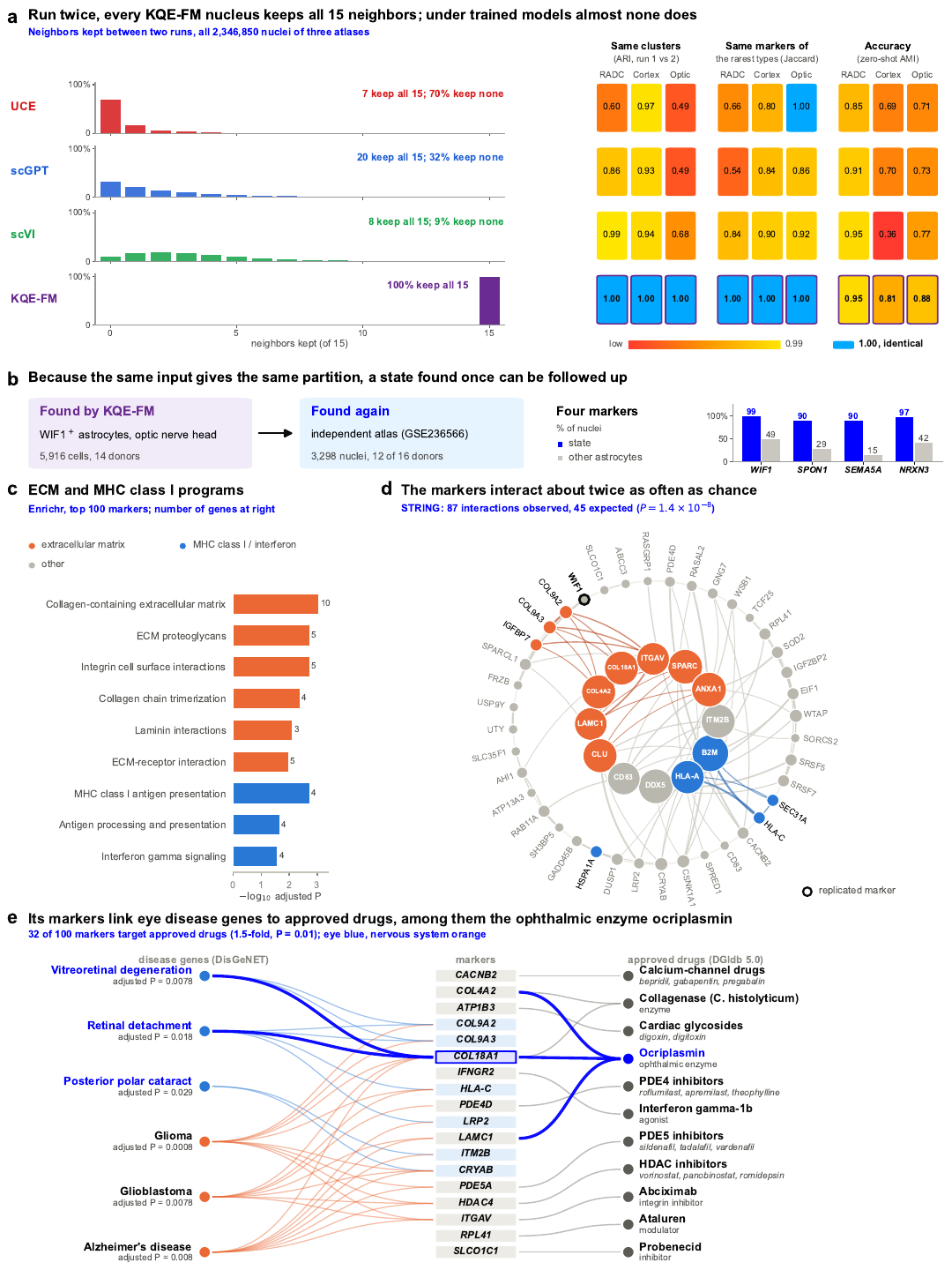}
\caption{\textbf{Trained foundation models change their neighbors, clusters and markers between runs; KQE-FM changes none of them, so a state it finds can be followed up.} \textbf{a}, Each model run twice on the same atlas. Left, number of its 15 exact nearest neighbors that a nucleus keeps between the two runs, over all 2,346,850 nuclei of the RADC brain, developing cortex and optic nerve atlases. Numbers: nuclei that keep all 15 and share that keeps none. Right, for each atlas: agreement of the two partitions (ARI), agreement of the top 20 markers of the six rarest types (Jaccard, mean) and zero-shot AMI (mean of the two runs). On the developing cortex the AMI is that of the five-cluster protocol (Supplementary Fig.~1a). For scGPT, the mean of the two runs (0.91 on RADC and 0.73 on the optic nerve) differs slightly from the values in Fig.~\ref{fig:flow}c and Supplementary Fig.~1a (0.89 and 0.72), which are taken from ref.~\cite{han2026kqe2}. Color runs from red (low) to yellow (0.99), with blue for 1.00; outlined, KQE-FM. \textbf{b}, The WIF1-positive optic nerve head astrocyte state found by KQE-FM without labels and found again in GSE236566. Bars: share of nuclei that detect each of the four markers in the matching GSE236566 subcluster and in the other astrocytes. \textbf{c}--\textbf{e}, Top 100 markers of the state (5,916 cells on all 83 donors). \textbf{c}, Enrichr terms (adjusted $P$) with the number of marker genes in each; orange, extracellular matrix; blue, MHC class I antigen presentation and interferon gamma signaling. \textbf{d}, STRING network of the markers. Middle ring: genes with five or more interactions; WIF1 (black outline) is a replicated marker. \textbf{e}, Left, DisGeNET terms of the eye (blue) and nervous system (orange) with adjusted $P < 0.05$. Right, approved drugs in DGIdb 5.0, grouped by drug class. Middle, the markers that join them. In all, 32 markers are targets of approved drugs, 1.5 times the share among the 9,746 genes expressed in astrocytes ($P = 0.01$).}
\label{fig:summary}
\end{figure}

\textit{Replication in another laboratory.} This state replicated in an independent single-nucleus RNA sequencing atlas of the human optic nerve and optic nerve head from another laboratory (GSE236566 \cite{monavarfeshani2023}; 94,781 nuclei, 16 donors). None of these donors took part in discovery. We scored its 32,034 astrocytes using the state's top four markers: WIF1, SPON1, SEMA5A and NRXN3 (Supplementary Fig.~4c). The top-scoring subcluster contained 3,298 nuclei (10.3\%), all originating from the optic nerve head. These nuclei spanned 12 donors with at least five nuclei each, and no donor contributed over 22\%. The state was present in both sexes. With donor sex called from XIST and Y-chromosome genes, 2,598 nuclei came from male and 700 from female donors; nine male and three female donors contributed at least five nuclei each, and WIF1 was detected in 99\% of the nuclei of either sex. Within this subcluster, the four markers appeared in 99\%, 90\%, 90\% and 97\% of nuclei. In other astrocytes, their detection rates were only 49\%, 29\%, 15\% and 42\% (log$_2$ fold changes 3.6, 2.4, 2.7 and 4.8). The subcluster's marker score exceeded that of all 200 expression-matched sets of four random genes ($P = 0.005$; Fig.~\ref{fig:summary}b and Methods).

This state corresponds to cluster C8 in the independent atlas. Its authors had reported three WIF1-positive optic nerve head astrocyte clusters (C6, C8 and C11), with C11 resembling retinal astrocytes \cite{monavarfeshani2023}. The matched subcluster expressed the C8 marker LINC01727 (40\% versus 1\% in other astrocytes) rather than the C11 marker DACH1 (6\% versus 3\%). KQE-FM thus recovered, without labels and from different donors, an independently replicated state missing from the discovery atlas's annotations.

This population has an astrocyte identity rather than that of retinal M\"uller glia. Specifically, RLBP1 appeared in 6\% of its cells versus 88\% of retinal M\"uller cells, whereas GFAP appeared in 83\% versus 16\% (Methods). It shares its WIF1-positive program with retinal astrocytes (98\% WIF1-positive, 72\% PAX2-positive), which migrate into the retina from the optic nerve \cite{watanabe1988}. By contrast, WIF1 appeared in only 26\% of astrocytes in the optic nerve proper.

\textit{Pathways and drug targets.} The state's top 100 markers, computed across all donors, were enriched for extracellular-matrix (ECM) programs \cite{kuleshov2016}. Enriched pathways included collagen-containing extracellular matrix (adjusted $P = 0.0009$), along with ECM proteoglycans and integrin cell surface interactions (adjusted $P = 0.0018$). They were also enriched for major histocompatibility complex (MHC) class I antigen presentation (adjusted $P = 0.0018$). Their encoded proteins interacted more frequently than expected by chance (87 STRING interactions versus 45 expected; $P = 1.4 \times 10^{-8}$; Fig.~\ref{fig:summary}c,d) \cite{szklarczyk2023}. These markers also include genes linked to vitreoretinal degeneration and retinal detachment, namely COL18A1, COL9A2 and COL9A3 (adjusted $P = 0.008$ and $0.018$) \cite{pinero2020}. Notably, 32 markers are targets of approved drugs, representing a 1.5-fold enrichment over astrocyte-expressed genes ($P = 0.01$) \cite{cannon2024}. These drugs include the ophthalmic enzyme ocriplasmin (targeting LAMC1, COL4A2 and COL18A1) and phosphodiesterase 5 (PDE5) inhibitors (targeting PDE5A) (Fig.~\ref{fig:summary}e).

\section*{Discussion}
KQE-FM was the only model that was both reproducible and the most accurate (Fig.~\ref{fig:summary}a). When run with released code and default settings, UCE, scGPT and scVI changed their neighbors, clusters and markers between runs. KQE-FM changed none of them and achieved the highest accuracy on the three atlases on which all models were run (AMI 0.81 to 0.95).

Two properties set KQE-FM apart from current foundation models. First, it is computed rather than trained. One exact decomposition of 2,990,000 cells took 5.6 hours on a single server, compared with 40 days on 24 graphics processors for the 33-layer UCE model \cite{rosen2023preprint}. Second, it is interpretable: the model consists of a mean, 132 gene loadings and their singular values, making every cell coordinate a weighted sum of named genes. Moreover, the label-free variance share indicates before clustering whether a new atlas lies within the reference span.

\textit{Leakage control.} We also tested whether data leakage shaped our comparisons. In the heart-atlas control, SeeMeBefore detected label exposure but found no gain from expression-only exposure, the sole exposure present in a counts corpus. Thus, in this control, run-to-run variability, not leakage, separates the models. This variability stems from random gene sampling at inference. Although hidden by summary scores, it alters downstream biology through shifting clusters and markers.

\textit{A reproducibility test.} UCE, scGPT and scVI failed our reproducibility test on every atlas where they ran twice (38 tests total), whereas KQE-FM passed on all 17 atlases. A model passes if, across two runs on the same input with the same settings, a cell retains on average at least half of its 15 nearest neighbors. UCE kept only 1.1\% to 6.7\% of neighbors, scGPT kept 5.4\% to 32.9\% and scVI kept 11.1\% to 35.1\%. Geneformer, which ranks genes without sampling, kept 99.9\% of neighbors across two RADC runs on different servers, with 98.6\% of nuclei keeping all 15. KQE-FM kept 100\%. Failing this test signals a lack of run-to-run reproducibility. This loss is both computational, as identical inputs yield different neighbors, and biological, as the resulting clusters and markers change (Figs.~\ref{fig:repro} and \ref{fig:scale}).

\textit{A seed is not a remedy.} Fixing the random seed does not solve this variability. It merely freezes one random gene draw per cell, while another seed yields a different draw and a different answer. Nothing in the data indicates which draw is correct. A cell state that appears under one seed but vanishes under another reflects the draw, not the biology. In KQE-FM, cell representations, neighbors and fidelities involve no randomness, so no seed can alter them.

\textit{Three criteria.} We propose three criteria a single-cell foundation model should meet before its outputs guide biology: zero-shot accuracy on new atlases, resistance to exposure-driven score inflation (SeeMeBefore) and reproducibility across runs. In our tests, scGPT met the second criterion in controls, but both scGPT and UCE failed the third. Geneformer passed the third but was less accurate. Its zero-shot AMI was 0.454 on the developing cortex, 0.760 on the optic nerve and 0.875 on RADC, compared with 0.813, 0.879 and 0.953 for KQE-FM. KQE-FM outperformed scGPT and scVI on all six test atlases, and outperformed UCE on all three atlases where UCE ran. It also passed the reproducibility test on all 17 atlases, with none of the six test atlases in its reference.

\textit{A state that can be followed up.} Because identical inputs yield identical partitions, fine cell states discovered by KQE-FM can be reliably followed up. The WIF1-positive state in optic nerve head astrocytes, found in one laboratory's donors, replicated in an independent laboratory's donors, where it had been reported as cluster C8. Its markers (WIF1, SPON1, SEMA5A and NRXN3) provide concrete targets for spatial and functional studies.

\textit{Scope.} KQE-FM has a clearly defined scope. Because its reference is human, analyzing other species requires a species-specific reference. Accuracy tracks the share of an atlas spanned by the reference, which can be checked before clustering. On the fetal atlas, frozen directions captured 28\% of between-type variance, and KQE-FM reached an AMI of 0.740. Removing the closest atlases lowered this share, suggesting that adding new tissues expands coverage. Even without the retina atlas in the reference, KQE-FM still outperformed every trained model on the optic nerve (AMI 0.776 versus 0.879 with it). Its clustering step requires the number of cell types as input. Overall, KQE-FM is built for representation, clustering, annotation and cell-state discovery, whereas generative and perturbation-prediction tasks remain the domain of trained models.

\textit{Quantum machine learning.} For quantum machine learning, KQE-FM is a novel quantum approach. Most approaches rely on deep, entangled, trained circuits that suffer from vanishing gradients and shot noise \cite{havlicek2019,mcclean2018}. KQE-FM drops this stereotype: it retains the quantum-state representation while removing both entanglement and training, yet handles mega-scale data, 17.2 million cells in 17 atlases, in a reproducible way. A quantum encoding need not be entangled. Without entanglement, every state and fidelity is computed exactly instead of estimated from repeated measurements, which is the key to reproducibility. The result is a quantum representation more stable than standard distances. It returns identical outputs on every run and, when 5\% of cells carry an outlier, preserves clusters where Euclidean and cosine distances fail (Fig.~\ref{fig:outlier}).

\textit{Conclusion.} KQE-FM is built from a single exact decomposition of 2,990,000 cells and read out via an entanglement-free quantum encoding. It returned identical neighbors, clusters and markers on every run and achieved the highest zero-shot accuracy on the atlases on which all models were compared. Computing rather than training a quantum foundation model guarantees reproducibility in single-cell biology and offers other fields a path toward verifiable foundation models. A foundation model for cells need not be trained to be accurate, but it must give the same answer twice.

\FloatBarrier
\renewcommand{\refname}{References}

\section*{Methods}

\textit{Reference.} The reference comprises 13 human atlases from CZ CELLxGENE Discover \cite{cellxgene2025}. These include blood (AIDA) \cite{kock2025}, bone marrow \cite{whittle2025}, developing brain \cite{braun2023}, gut \cite{elmentaite2021}, heart \cite{reichart2022}, lung (HLCA core) \cite{sikkema2023} and ovarian cancer \cite{vazquez2022}. They also include a five-region Parkinson's disease brain atlas \cite{prashant2024}, two PsychAD cohorts \cite{lee2024radc}, retina \cite{li2026retina}, thymus \cite{yayon2024} and SEA-AD middle temporal gyrus \cite{gabitto2024}. We randomly sample 230,000 cells per atlas (seed 0), or all cells when fewer are available. Raw counts are taken from the raw layer when present.

\textit{Shared gene set.} Genes are indexed by Ensembl identifiers. The shared gene set is the union of Ensembl identifiers across all reference atlases. Any atlas indexed by gene symbols is mapped to Ensembl identifiers using the reference symbol columns, and unmapped symbols are dropped.

\textit{Preprocessing.} Let $c_{ig}$ denote the count of gene $g$ in cell $i$, $n$ the number of reference cells and $n_g$ the number of reference cells with $c_{ig} > 0$. The inverse document frequency weight of gene $g$ is $w_g = \log\big((n+1)/(n_g+1)\big) / \max_{h} \log\big((n+1)/(n_h+1)\big)$, where the maximum runs over all genes $h$. Following KQE-2 \cite{han2026kqe2}, each cell is normalized to
\begin{equation}
z_{ig} = \frac{w_g \log(1 + c_{ig})}{\big\| \big(w_h \log(1 + c_{ih})\big)_h \big\|},
\label{eq:prep}
\end{equation}
where $\|\cdot\|$ denotes the Euclidean norm throughout, here taken over all genes $h$. New atlases reuse the frozen reference weights $w_g$. Genes outside the shared set are dropped, and missing shared genes are set to zero.

\textit{Exact decomposition.} Let $Z$ be the $n \times p$ reference matrix from Eq.~\ref{eq:prep} ($n$ cells, $p$ genes), $\mu$ its column mean and $\mathbf{1}$ the $n$-vector of ones. We compute the 132 leading singular triplets of $Z - \mathbf{1}\mu^{\top}$ using ARPACK \cite{lehoucq1998} on the implicitly centered matrix. Starting from a fixed vector of ones ensures that no randomness enters the decomposition. Let $\sigma_1 \ge \dots \ge \sigma_{132}$ be the singular values and $v_1, \dots, v_{132}$ the right singular vectors. KQE-FM is then stored as the frozen tuple $(\text{genes}, w, \mu, V, \sigma, n)$, where $V = [v_1, \dots, v_{132}]$, $w$ holds the gene weights $w_g$ and $\sigma$ holds the singular values.

\textit{Projection.} Any cell $z$, preprocessed via Eq.~\ref{eq:prep} with the reference weights, is mapped to 132 whitened scores:
\begin{equation}
x_q = \sqrt{n}\, \frac{(z - \mu)^{\top} v_q}{\sigma_q}, \qquad q = 1, \dots, 132.
\label{eq:proj}
\end{equation}
These scores have unit variance across the reference cells.

\textit{Quantum encoding.} The 132 scores are grouped into $B = 22$ blocks of $l = 6$ scores. Each score $x$ prepares one qubit from $|0\rangle$ via
\begin{equation}
|\chi(x)\rangle = \prod_{u=1}^{3} R_Z(s x)\, R_Y\big(2^{-(u-1)} s x\big)\, |0\rangle, \qquad s = 0.19.
\label{eq:enc}
\end{equation}
Here, $|0\rangle$ is the qubit ground state, while $R_Y(\theta) = e^{-i\theta \mathsf{Y}/2}$ and $R_Z(\theta) = e^{-i\theta \mathsf{Z}/2}$ are rotations by angle $\theta$ about the Pauli $\mathsf{Y}$ and $\mathsf{Z}$ axes. The index $u$ labels the three layers, and $s$ sets the rotation scale. Because no entangling gates are used, each cell forms the product state $|\psi\rangle = \bigotimes_{q=1}^{132} |\chi(x_q)\rangle$. We extract 726 features per cell: the single-qubit expectations $\langle \mathsf{X}_q \rangle$, $\langle \mathsf{Y}_q \rangle$ and $\langle \mathsf{Z}_q \rangle$, plus the within-block pairwise expectations $\langle \mathsf{Z}_a \mathsf{Z}_b \rangle$ ($a < b$). The fidelity between two cells has the closed form $F = \prod_{q=1}^{132} (1 + \mathbf{r}_q \cdot \mathbf{r}'_q)/2$, where $\mathbf{r}_q = (\langle \mathsf{X}_q \rangle, \langle \mathsf{Y}_q \rangle, \langle \mathsf{Z}_q \rangle)$ and $\mathbf{r}'_q$ are their Bloch vectors on qubit $q$ \cite{han2026kqe2}.

\textit{Encoding settings.} The encoding uses the settings of KQE-2, which were fixed without labels \cite{han2026kqe2}. They are six qubits per block, the rounded data entropy of the signal directions (five to seven across atlases), and the rotation scale $s = 0.19$ with three layers. The scale and the layers were chosen by the stability of the Leiden partition across seeds. KQE-FM changes none of them. The distance between two cells is the distance between their quantum states, with $F = \prod_{q=1}^{132} (1 - \delta_q^2/4)$ over the chord lengths $\delta_q = \|\mathbf{r}_q - \mathbf{r}'_q\|$ between their Bloch vectors. The same circuit runs on superconducting processors \cite{han2026kqe2}. When cells carry technical outliers, clustering by this comparison keeps the cell types apart, whereas clustering by Euclidean or cosine distance on the same scores does not (Fig.~\ref{fig:outlier}; Supplementary Fig.~2).

\textit{Exactness and Q-PSC.} The reference cells are drawn with a fixed seed, the decomposition starts from a fixed vector and the projection is a matrix product. The Bloch vectors and the fidelity have closed forms that never form the $2^{132}$ amplitudes of a state. The graph of the 15 nearest states is certified exact before it is clustered (the certified search is described under Computational complexity). This clustering, quantum precision shrinkage clustering (Q-PSC), joins each cell to its 15 nearest states with edges weighted by their fidelity \cite{han2026kqe2}. With $k$ the number of clusters requested, it divides the graph with Leiden into $\mathrm{round}(1.5k)$ clusters. It then merges, one pair at a time, the two clusters with the largest summed fidelity relative to their size until $k$ remain (Supplementary Note 1). Every step is deterministic.

\textit{Reference sampling test.} The model is rebuilt four times with reference seeds 1 to 4, with 230,000 cells per atlas and every other step as for KQE-FM. For all cells of an atlas, the exact 15 nearest neighbors in the Bloch vectors of a rebuild are compared with those of KQE-FM. Q-PSC is run on each rebuild at the annotated number of types and compared with Q-PSC on KQE-FM by the ARI.

\textit{Directions of KQE-FM and of KQE-2 on the developing cortex.} Each of the 132 directions of each representation is standardized over the atlas. The representations are the KQE-FM scores of all 693,544 cells and the KQE-2 scores of the 5,000 highly variable genes selected by its gene-set rule \cite{han2026kqe2}. For each direction we compute $\eta^2$, the share of its variance explained by the annotated type. Whitened directions have equal weight in the distance, so the mean $\eta^2$ is the share of the distance that separates the types.

\textit{Transfer diagnostic.} From each test atlas, 30,000 cells are drawn (seed 0) and preprocessed with the reference weights (Eq.~\ref{eq:prep}). Let $A$ be the resulting matrix, $\bar a$ its column mean, $\mathbf{1}$ the vector of ones and $V$ the frozen directions. Let $W$ hold the 132 leading right singular vectors of $A - \mathbf{1}\bar a^{\top}$ (ARPACK, start vector of ones). The share of the total variance is $\|(A - \mathbf{1}\bar a^{\top})V\|_F^2 / \|(A - \mathbf{1}\bar a^{\top})W\|_F^2$, where $\|\cdot\|_F$ is the Frobenius norm. With $\bar a_t$ the mean of the $m_t$ cells of annotated type $t$, the share of the variance between types is $\sum_t m_t \|V^{\top}(\bar a_t - \bar a)\|^2 / \sum_t m_t \|W^{\top}(\bar a_t - \bar a)\|^2$. Labels enter only this diagnostic, never the model. The rank correlation with zero-shot AMI (Q-PSC, Supplementary Fig.~1a) is tested exactly over all $6!$ orderings.

\textit{Outlier test.} The test uses the frozen scores of all cells of an atlas (RADC, Siletti, optic nerve, developing cortex, fetal and Tabula Sapiens). We draw 5\% of the cells (seed 0; also 1\%, 10\% and 20\% on RADC and the Siletti atlas). Each drawn cell receives a shift of $\pm M$ (random sign) in one random direction, with $M = 10$ standard deviations, and also $M = 5$ and 20 on RADC and the Siletti atlas. Three comparisons are used: Euclidean distance on the scores, cosine distance (Euclidean distance after every cell is scaled to unit length) and the fidelity of the quantum states. For each, the exact 15 nearest neighbors are recomputed. For the shifted cells we report the share of their clean neighbors kept and the share of neighbors with the same annotated type. For $M = 10$ the three graphs are clustered identically (Leiden to $\mathrm{round}(1.5k)$ clusters, seed 0, resolution bisected from 0.0001 to 6.0, then merging to $k$ as in Q-PSC). The partitions are scored by AMI on all cells and on the shifted cells.

\textit{Proposition 1 (one extreme value).} In plain words, one extreme value can replace every neighbor of a cell under Euclidean distance. Under the quantum encoding it can move each distance between Bloch vectors only by a bounded amount. Formally, consider an atlas of $m$ cells, of which $m_t$ are of type $t$. Let the whitened scores $x_i \in \mathbb{R}^{132}$ of cell $i$ carry a shift $M$ in one direction $q$, such as a technical outlier. (a) Under Euclidean distance on the scores, take any number $K$ of neighbors. For $M$ large enough, the $K$ nearest neighbors of cell $i$ are the $K$ cells with the largest score in direction $q$, whatever their scores in the other 131 directions. If the score in that direction is independent of the cell type, the expected share of these neighbors that belong to the type $t$ of cell $i$ tends to $(m_t - 1)/(m - 1)$, the frequency of $t$ among the other cells. (b) Under the quantum encoding, the squared distance between the Bloch vectors of cell $i$ and any cell $j$ changes by at most 4 for every $M$, because each chord satisfies $\delta_q \le 2$. Suppose the squared distance of cell $i$ to the nearest cell outside its $K$ nearest neighbors exceeds that to its $K$th neighbor by more than 8. Then its $K$ nearest neighbors do not change for any $M$.

\textit{Proof of Proposition 1.} (a) Write $x_i' = x_i + M e_q$, where $e_q$ is the unit vector of direction $q$, and let $x_{jq}$ be the score of cell $j$ in direction $q$. For every cell $j$, $\|x_i' - x_j\|^2 = \|x_i - x_j\|^2 + 2M(x_{iq} - x_{jq}) + M^2$. Let $\gamma > 0$ be the smallest gap between distinct values of $x_{jq}$ and $\Delta$ the largest difference of $\|x_i - x_j\|^2$ over pairs of cells $j$. For $M > \Delta/(2\gamma)$, cell $j$ is nearer than cell $j'$ whenever $x_{jq} > x_{j'q}$, so the $K$ nearest neighbors are the $K$ cells with the largest $x_{jq}$, independently of the other directions. If the values $x_{jq}$ of the other $m - 1$ cells are exchangeable and independent of type, these $K$ cells are a uniformly random subset of the other cells. The expected share of type $t$ among them is $(m_t - 1)/(m - 1)$. (b) The squared distance between the Bloch vectors of cells $i$ and $j$ is $\sum_{q'=1}^{132} \delta_{q'}^2$ with $\delta_{q'} = \|\mathbf{r}_{iq'} - \mathbf{r}_{jq'}\| \in [0, 2]$, where $\mathbf{r}_{iq'}$ and $\mathbf{r}_{jq'}$ are their unit Bloch vectors on qubit $q'$. A shift in direction $q$ changes only the term $\delta_q^2$, which stays in $[0, 4]$, so every squared distance from cell $i$ changes by at most 4. If the gap between the squared distance to the $K$th neighbor and to the nearest other cell exceeds 8, no change of at most 4 in each distance can reverse their order. $\square$ The proof was checked by machine in Lean 4 (Supplementary Note 2).

\textit{Support for Proposition 1 from the data.} Part (b) concerns the summed squared chord distance, by which the candidate neighbors are found. The final ranking of the candidates by $-\log F$ is measured directly in the outlier test, which agrees with both parts (Supplementary Fig.~2). With a shift of 20 standard deviations, the shifted RADC nuclei kept none of their 15 clean neighbors under Euclidean distance. The share of their neighbors with the same annotated type fell from 99.4\% to 64.2\%. Under the quantum encoding this share was 99.4\% for a shift of 10 and 82.2\% for a shift of 20.

\textit{Shallow sequencing test.} The raw count of every gene in every nucleus is downsampled binomially to a share $f$ of the reads (seed 0). At 10\% and 5\% of the reads, seeds 1 and 2 are also used for KQE-FM, scanpy and scVI, and the mean of the three draws is reported. For KQE-FM the downsampled counts are projected with the frozen model (Eqs.~\ref{eq:prep} and \ref{eq:proj}) without refitting. Two methods are refitted to the downsampled counts: scanpy \cite{wolf2018} (2,000 highly variable genes, 50 principal components) and scVI \cite{lopez2018} (the same genes, 30 latent dimensions). scGPT embeds the downsampled counts zero-shot with its whole-human weights.

Every representation is scored by the share of the exact 15 nearest neighbors with the same annotated type and by the AMI of one clustering. This clustering is Leiden to $\mathrm{round}(1.5k)$ clusters (seed 0, resolution bisected from 0.0001 to 6.0), then merging to $k$ as in Q-PSC. For the comparison of the encoding, the same downsampled KQE-FM scores are clustered from the Euclidean 15-nearest-neighbor graph and from the certified graph of the 15 nearest quantum states. The outlier is added as in the outlier test with $M = 10$. The scores of KQE-2 on the developing cortex are those of its gene-set rule (5,000 highly variable genes, exact decomposition) \cite{han2026kqe2}.

\textit{Clustering and scoring.} Each atlas is clustered at its annotated number of types $k$ in two ways. The first is Leiden \cite{traag2019} at $k$ on the 15-nearest-neighbor graph of the features with UMAP weights \cite{mcinnes2018}. The resolution is bisected from 0.02 to 3.0 in at most 12 steps, with seeds 0, 1 and 2. The second is Q-PSC on the certified graph of the 15 nearest quantum states \cite{han2026kqe2}. Agreement with the annotation is the adjusted mutual information (AMI) \cite{vinh2010}. On the developing cortex every method is scored with the resolution bisected from 0.0001 to 6.0 in at most 40 steps, which gives exactly five clusters for every method.

\textit{Computational complexity.} Let $n$ and $p$ be the numbers of reference cells and genes and nnz the number of nonzero entries of the reference matrix. Let $L = 132$ be the number of directions and $\tau = 3$ the number of layers, with $B = 22$ blocks of $l = 6$ qubits, $K = 15$ neighbors and $m$ the number of cells of a new atlas. The build phase reads and preprocesses the reference in $O(\mathrm{nnz})$ time and computes the decomposition in $O\big(I(\mathrm{nnz} + (n+p)L)\big)$ time for $I$ Lanczos iterations. The memory is $O(\mathrm{nnz} + (n+p)L)$, because centering is applied inside each matrix product and the matrix stays sparse. The model holds $pL + 2p + L$ numbers. In practice, the model was built on one server: drawing the 2,990,000 reference cells took 26 minutes and the exact decomposition 5.6 hours, with no graphics processor and no training. Applying it to an atlas of 0.69 to 1.14 million cells, including projection, encoding and Q-PSC, took 20 to 51 minutes. UCE was trained for 40 days on 24 graphics processors \cite{rosen2023preprint}.

Let $\mathrm{nnz}_{\mathrm{new}}$ be the number of nonzero entries of the new atlas. In the use phase, projection takes $O(\mathrm{nnz}_{\mathrm{new}} L)$ time, the Bloch vectors $O(mL\tau)$, the 726 features $O\big(m(3L + B\,l(l-1)/2)\big)$, and the fidelity of two cells $O(L)$, since a product state never forms its $2^{132}$ amplitudes. The certified search computes Euclidean candidates exactly on a graphics processor, the exact $-\log F$ of $C$ candidates per cell in $O(mCL)$ time, and an exhaustive search only for the cells without a certificate \cite{han2026kqe2}. Q-PSC runs Leiden on a graph with $mK$ edges. Every step specific to the model is linear in $m$; the nearest-neighbor search is shared with every clustering method compared.

Per cell, with $\nu$ detected genes, inference costs about $2\nu L + 4\nu + 300L$ floating-point operations, dominated by the projection ($8.5 \times 10^5$ for $\nu = 3{,}000$). A transformer layer costs $8D^2 + 4 D D_{\mathrm{ff}} + 4 S D$ operations per token for width $D$, feed-forward width $D_{\mathrm{ff}}$ and sequence length $S$. With the UCE values $D = 1{,}280$, $D_{\mathrm{ff}} = 5{,}120$, $S = 1{,}536$ and 33 layers, one cell costs about $2.4 \times 10^{12}$ operations, about $2.8 \times 10^6$ times more (our estimate for the 33-layer model; measured times in Supplementary Fig.~5). The UCE runs of this study use the released four-layer weights.

\textit{Label transfer.} The labeled reference holds up to 230,000 cells (seed 0) of each of 11 reference atlases. They are blood, bone marrow, developing brain, gut, heart, lung, ovarian cancer, the two PsychAD cohorts, thymus, and the M\"uller cells and astrocytes of the retina atlas. It holds 2,530,000 cells with 193 Cell Ontology labels, in the coordinates of Eq.~\ref{eq:proj}. For each test cell, the 200 reference cells nearest in summed squared chord distance between Bloch vectors are found exactly on a graphics processor. Their exact $-\log F$ is computed, and the 15 with the smallest $-\log F$ vote. A tie goes to the first label in alphabetical order.

CellTypist 1.7.1 \cite{dominguez2022} is trained on the same cells and labels. Counts are normalized to 10,000 per cell, log-transformed and limited to the 8,000 most variable genes of the reference (scanpy). The classifier is a logistic regression by stochastic gradient descent with mini-batches and feature selection (5,341 genes), and prediction without majority voting. Labels are scored with the Cell Ontology \cite{diehl2016} (release 2026-06-08, is\_a relations): a predicted label is correct if it equals the annotated label or is an ancestor or a descendant of it. Accuracy is taken over all cells of the atlas; the type average gives every annotated type equal weight.

\textit{Trained transformer foundation models.} UCE was run with its released code (GitHub snap-stanford/\allowbreak UCE, commit 9c41600) and four-layer weights. The input was raw counts restricted to the genes of its human vocabulary, with all cells kept (option filter off). The batch size was 50, on one RTX 6000 Ada graphics processor, and each atlas was run twice with identical input. scGPT embeddings are the three runs of the whole-human model of ref.~\cite{han2026kqe2}. Geneformer V2-104M \cite{theodoris2023} was run with its released weights and code (rank-value encoding of at most 4,096 genes, class-token embedding of the last layer, batch size 16) on the full atlases. For the run-to-run comparison, RADC was run once on an RTX A6000 and once on an RTX 6000 Ada graphics processor.

\textit{Run-to-run comparison.} Each trained model is run twice or more on the same input with its published inference code and default settings. The released UCE code draws the genes of a cell and the order of the chromosomes with a generator that it does not seed, and scGPT samples genes at inference in the same way. No seed was set for them; scVI was trained with seeds 0 and 1. KQE-FM was computed twice from the frozen model. Partitions are compared by ARI for each Leiden seed, and the 15 nearest neighbors of every cell are compared between runs. Markers are computed against the same reference nuclei in both runs. For display, each second-run cluster takes the color of the first-run cluster with which it shares the most nuclei. SR-tSNE maps \cite{han2026srtsne} start from t-SNE and take 1,000 steps of the smooth rank loss with weight 50. In Fig.~\ref{fig:flow}c, the Geneformer accuracy is the mean over Leiden seeds 0 to 2 (developing cortex: seed 0, one protocol), and its reproducibility comes from two runs on the full RADC atlas.

\textit{SeeMeBefore test.} Within one atlas, cells of donors that a model has seen in pretraining are labeled exposed and cells of the other donors unexposed. Exposure must be known. For KQE-FM it is, because its reference is listed. In the controls below it is created on purpose, so the exposed donors are known.

For every cell, purity is the share of its 15 nearest neighbors (exact, self excluded) with the same annotated type. For every donor and type, $d$ is the mean purity in the model embedding minus the mean purity in a baseline embedding that never saw a pretraining corpus (scanpy principal components or scVI). The statistic is $T = \frac{1}{|\mathcal{T}|}\sum_{t \in \mathcal{T}} \big(\bar d_{t,\text{exposed}} - \bar d_{t,\text{unexposed}}\big)$ over the set $\mathcal{T}$ of types with at least three donors in each group. Here $\bar d_{t,\text{exposed}}$ and $\bar d_{t,\text{unexposed}}$ are the means of $d$ over the exposed and the unexposed donors for type $t$. The one-sided $P$ value is obtained by permuting the exposure label across donors (10,000 permutations). It is $P = (b + 1)/(N + 1)$, where $N$ is the number of permutations and $b$ the number of them whose statistic is at least the observed $T$.

\textit{Reproducibility of the test.} SeeMeBefore gives the same verdict every time on a model that is computed, and may not on a model that samples genes. Suppose the embedding of a model is a deterministic function of its input, as for KQE-FM, and the permutations are drawn with a fixed seed. Then the SeeMeBefore statistic $T$ and its permutation $P$ value are the same on every run of the model on the same data. If the model samples genes at inference, $T$ is a random variable, and the outcome of the test can differ between runs of the same model on the same data. The reason is direct. The embedding of KQE-FM is a fixed function of the counts (see Exactness and Q-PSC). The exact 15 nearest neighbors of every cell, its purity, every difference $d$ of donor and type, and therefore $T$ are thus fixed. With a fixed seed the permutations, and therefore $P$, are fixed as well. For a model that samples genes at inference, the embedding changes between runs, and with it the neighbors, the purities, $T$ and $P$.

\textit{Support from the data.} Two computations of KQE-FM returned identical neighbors for all 17.2 million cells of 17 atlases (Fig.~\ref{fig:scale}), so every purity that enters $T$ is identical. Between two scGPT runs, 5.6 of 15.5 million cells kept none of their 15 nearest neighbors, so these purities change from run to run.

\textit{Malignant and benign leakage controls of SeeMeBefore.} On the 141,017-cell benchmark sample of the heart atlas, the whole-human scGPT model is fine-tuned on 40,000 cells drawn (seed 0) from the 18 normal donors. Training runs for two epochs (batch size 32, AdamW, learning rate $10^{-4}$, gradient norm clipped at 1, mixed precision), with the input of scGPT inference (binned expression, at most 1,200 genes, a class token). Malignant leakage: a classifier on the class token is trained to predict the 71 annotated cell states of these cells (cross-entropy). Benign leakage: the same cells, no labels, trained with the two expression objectives of scGPT pretraining, masked expression prediction from the gene tokens and from the cell embedding (mean squared error on 40\% masked genes). Every cell is then embedded by the class token of the fine-tuned encoder, and SeeMeBefore is run with the cell states as labels and scanpy or scVI as baseline, as above.

\textit{SeeMeBefore results.} The test detects exposure when exposure inflates a score. On the 141,017-cell benchmark sample of the heart atlas \cite{reichart2022}, we fine-tuned scGPT on the cells of the 18 normal donors only and embedded every cell again. Fine-tuned with the cell-state labels of these donors, a malignant leakage, scGPT gained more on the exposed donors than on the 61 disease donors ($T = +6.7$ points against scanpy and $+6.9$ against scVI). Both tests gave $P = 0.0001$, the smallest value that 10,000 permutations can give. Fine-tuned on the expression profiles of the same cells without labels, a benign leakage, it improved on all donors alike and the test returned no difference ($T = +0.1$ and $+0.4$ points, $P \ge 0.30$). The original model gave the same ($T = +0.3$ and $+0.5$ points, $P \ge 0.24$).

We repeated the control with exposure assigned at random. In each of five splits, half of the 18 normal donors and half of the 61 disease donors were drawn as exposed, and half of all cells were set aside. We fine-tuned scGPT on the other half of the cells of the exposed donors (up to 40,000 cells). $P$ was obtained by permuting exposure within normal and within disease donors (2,000 permutations). On the cells used in fine-tuning, the labels gave $T = +4.5$ points against scanpy (3.7 to 4.9 over the five splits) and $+4.9$ against scVI (4.3 to 5.7). All ten tests gave $P = 0.0005$, the smallest value that 2,000 permutations can give. The expression profiles alone gave $-0.1$ and $+0.3$ points ($-1.0$ to $+1.2$), and the original model $+0.1$ and $+0.5$ ($-0.9$ to $+2.0$). On the cells set aside, which the model never saw, the labels gave $0.0$ and $+0.4$ points ($-0.6$ to $+0.9$; $P \ge 0.11$, 10,000 permutations). The test therefore responds where the labels were seen, and only there.

This is what the theory of benign data leakage predicts. A model pretrained on expression profiles, the inputs, and never on cell-type annotations, the labels, has not seen the labels that score it. In this control, as in financial language models, input exposure left the score unchanged and label exposure inflated it. For KQE-FM, exposure is known without a test: its reference is listed, and none of the six test atlases is in it. The one test atlas that shares donors with the reference, the optic nerve, was also scored with the reference rebuilt without the retina atlas (Results).

\textit{Independent check of the optic nerve head astrocyte state.} GSE236566 provides counts of 139,979 nuclei of the human posterior eye. Its optic nerve donors are the 16 donors of the second source of the optic nerve atlas, whose nuclei were left out of discovery. The 94,781 nuclei of optic nerve and optic nerve head samples (16 donors) are kept. Counts are normalized to 10,000 and log-transformed. The nuclei are clustered with 2,000 highly variable genes, 30 principal components and Leiden (resolution 1.0, seed 0). Astrocytes are the clusters whose mean GFAP, AQP4 and ALDH1L1 score exceeds the mean of all clusters by half a standard deviation. The astrocytes are clustered again (resolution 0.5, seed 0) and scored for WIF1, SPON1, SEMA5A and NRXN3 (scanpy score\_genes). The subcluster with the highest score is reported. The null distribution repeats the same choice with 200 sets of four genes, each matched in mean expression to one marker. The sex of a donor is called from its nuclei: male donors detect USP9Y, UTY or DDX3Y in 78\% to 92\% of their nuclei and XIST in under 1\%, and female donors detect XIST in 95\% to 97\% and these Y-chromosome genes in under 2\%.

\textit{Pathways and interactions of the optic nerve head astrocyte state.} The markers of the state on all 83 donors are ranked by a Wilcoxon test against the rest of the parent type (log$_2$ fold change above 1, adjusted $P < 10^{-10}$). The first 100 with a gene symbol are tested with Enrichr \cite{kuleshov2016} (KEGG 2021, GO Biological Process and Cellular Component 2023, Reactome 2022; Benjamini--Hochberg adjusted $P$). They are also tested with STRING v12 \cite{szklarczyk2023} (\textit{Homo sapiens}, combined score of at least 0.4; network and protein interaction enrichment). Disease genes are DisGeNET terms in Enrichr \cite{pinero2020}; the eye and nervous-system terms with adjusted $P < 0.05$ are shown. Approved-drug targets are taken from DGIdb 5.0 \cite{cannon2024}. The background is the 9,746 genes detected in at least 5\% of 30,000 random astrocytes of the optic nerve atlas (seed 0), of which 2,109 (21.6\%) are approved-drug targets. All 100 markers are in it, and the test is one-sided hypergeometric.

\textit{Glial identity of the optic nerve head astrocyte state.} Five groups of cells are compared. Three come from the optic nerve atlas: the state, the other astrocytes of the optic nerve head and those of the optic nerve proper (tissue of each sample). Two come from the retina atlas: the M\"uller cells and the astrocytes. Up to 20,000 cells per group (seed 0) are scored for the share that detect RLBP1, GLUL, GFAP, PAX2, WIF1, SPON1, SEMA5A and NRXN3 (count above 0).

\textit{Statistics.} Spearman rank correlations are tested two-sided. The permutation tests of SeeMeBefore, the test against random gene sets and the hypergeometric test are one-sided. Enrichment $P$ values are adjusted by the Benjamini--Hochberg method.

\textit{Reporting summary.} Further information on research design is available in the Nature Portfolio Reporting Summary linked to this article.

\textit{Use of large language models.} A large language model was used to correct and test the analysis code. The author takes responsibility for all content of this work.

\section*{Data availability}
All atlases are public on CZ CELLxGENE Discover. Their dataset identifiers are listed in Supplementary Table 4. The independent single-nucleus atlas of the human optic nerve and optic nerve head is available from the Gene Expression Omnibus under accession GSE236566 \cite{monavarfeshani2023}.

\section*{Code availability}
The KQE-FM package is available at \url{https://github.com/hank08819/QFM} under the MIT license. The model can be rebuilt from the public reference atlases listed in Methods with the command \texttt{kqefm build}. The quantum encoding and Q-PSC are provided by the scKQE-2 package (\url{https://github.com/hank08819/scKQE-2}). The Lean 4 proof of Proposition~1 is in the folder \texttt{lean} of the QFM repository.

\section*{Acknowledgements}
KQE-FM builds on kernel quantum encoding, which the author began in September 2021, and follows more than five years of sustained work on the quantum encoding of single-cell data. The author dedicates this work to the memory of the author's mother, Xiuyu Deng (\begin{CJK}{UTF8}{gbsn}邓秀玉\end{CJK}; 1940--2020), whose encouragement and care enlightened the author's whole life.

\section*{Author contributions}
H.H. conceived the study, developed the method, performed all analyses and wrote the manuscript.

\section*{Competing interests}
The author declares no competing interests.

\clearpage
\onecolumn
\begin{figure}[p]
\centering
\includegraphics[width=\textwidth,height=0.80\textheight,keepaspectratio]{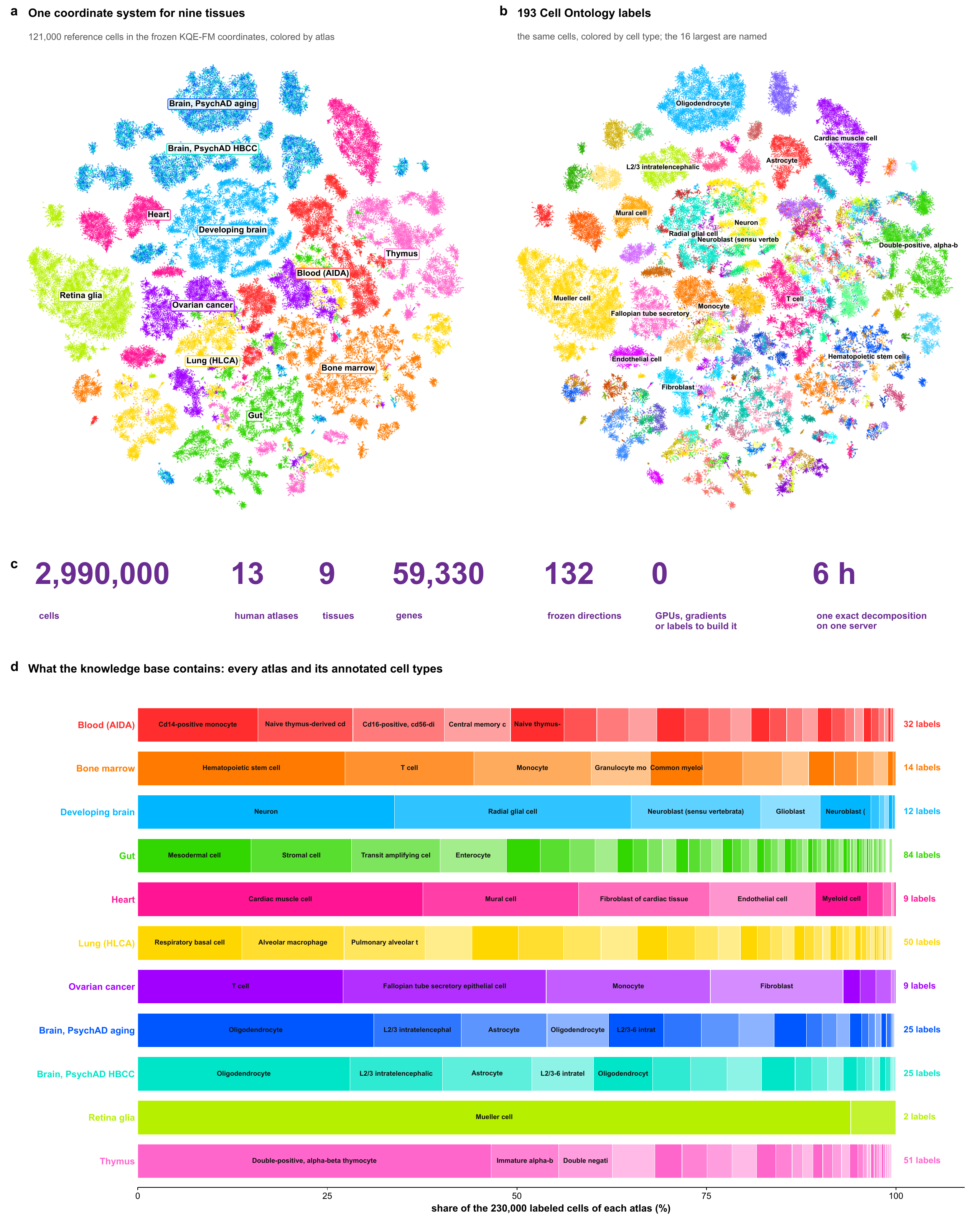}
\caption*{\textbf{Extended Data Fig. 1 $|$ The knowledge base of KQE-FM holds 193 cell types of nine tissues in one frozen coordinate system.} \textbf{a}, 121,000 labeled reference cells (11,000 per atlas, seed 0) in the frozen coordinates of KQE-FM, colored by atlas; SR-tSNE map \cite{han2026srtsne} of their quantum features. \textbf{b}, The same cells colored by Cell Ontology label; the 16 largest labels are named. \textbf{c}, Size of the reference and cost of building it (Methods). \textbf{d}, Annotated cell types of the 2,530,000 labeled reference cells, by atlas; each segment is one label.}
\end{figure}
\clearpage
\begin{figure}[p]
\centering
\includegraphics[width=\textwidth,height=0.80\textheight,keepaspectratio]{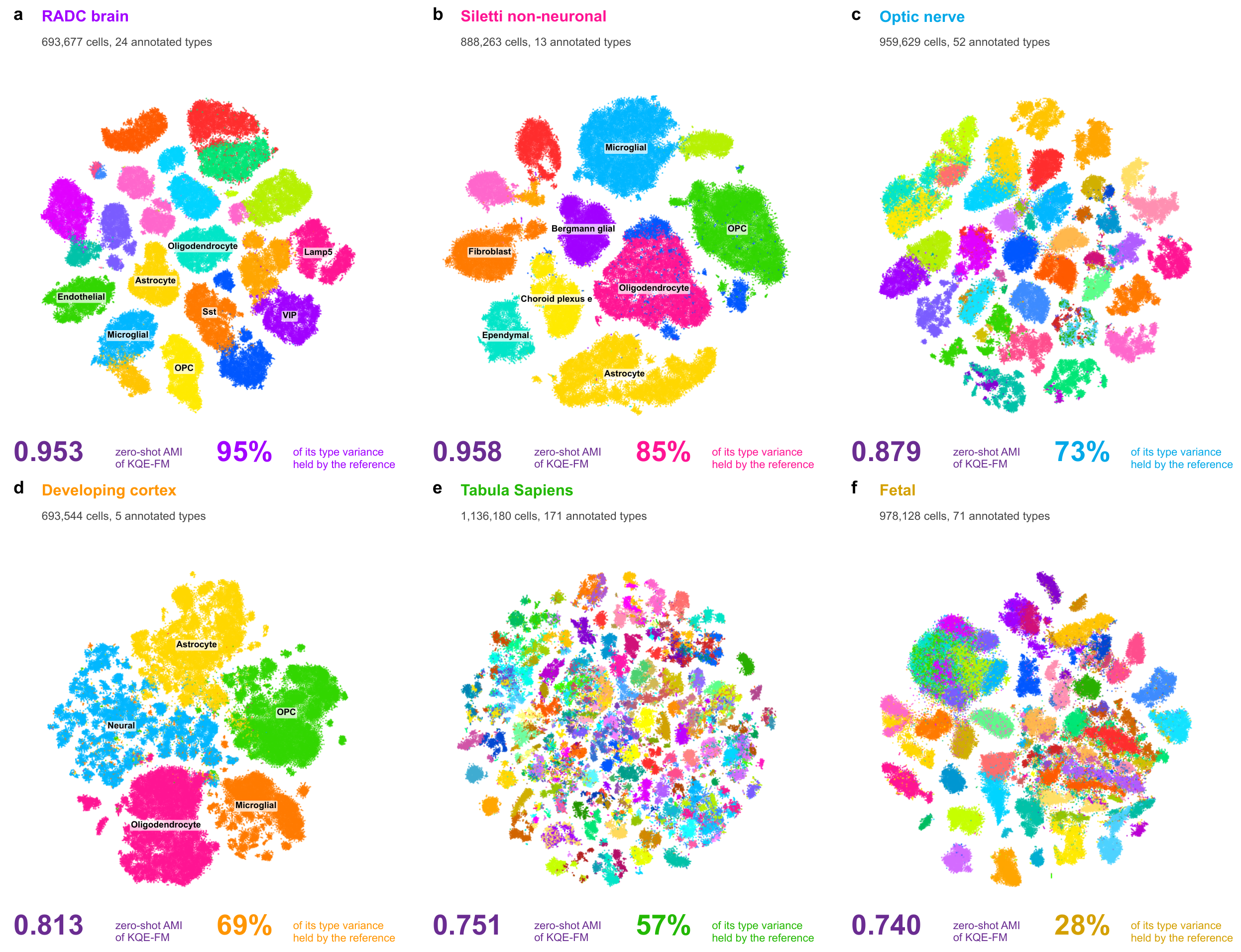}
\caption*{\textbf{Extended Data Fig. 2 $|$ The frozen coordinates of KQE-FM separate the annotated cell types of six atlases outside the reference.} Zero-shot AMI ranges from 0.740 to 0.958 and follows the share of the between-type variance that the frozen directions hold (28\% to 95\%). \textbf{a}--\textbf{f}, SR-tSNE maps of the quantum features of about 120,000 cells of each test atlas (at most a fixed number of cells per annotated type, seed 0), colored by annotated type. Below each map: zero-shot AMI of KQE-FM (Supplementary Fig.~1a) and the share of the variance between the annotated types that the frozen directions hold.}
\end{figure}
\clearpage
\begin{figure}[p]
\centering
\includegraphics[width=\textwidth,height=0.80\textheight,keepaspectratio]{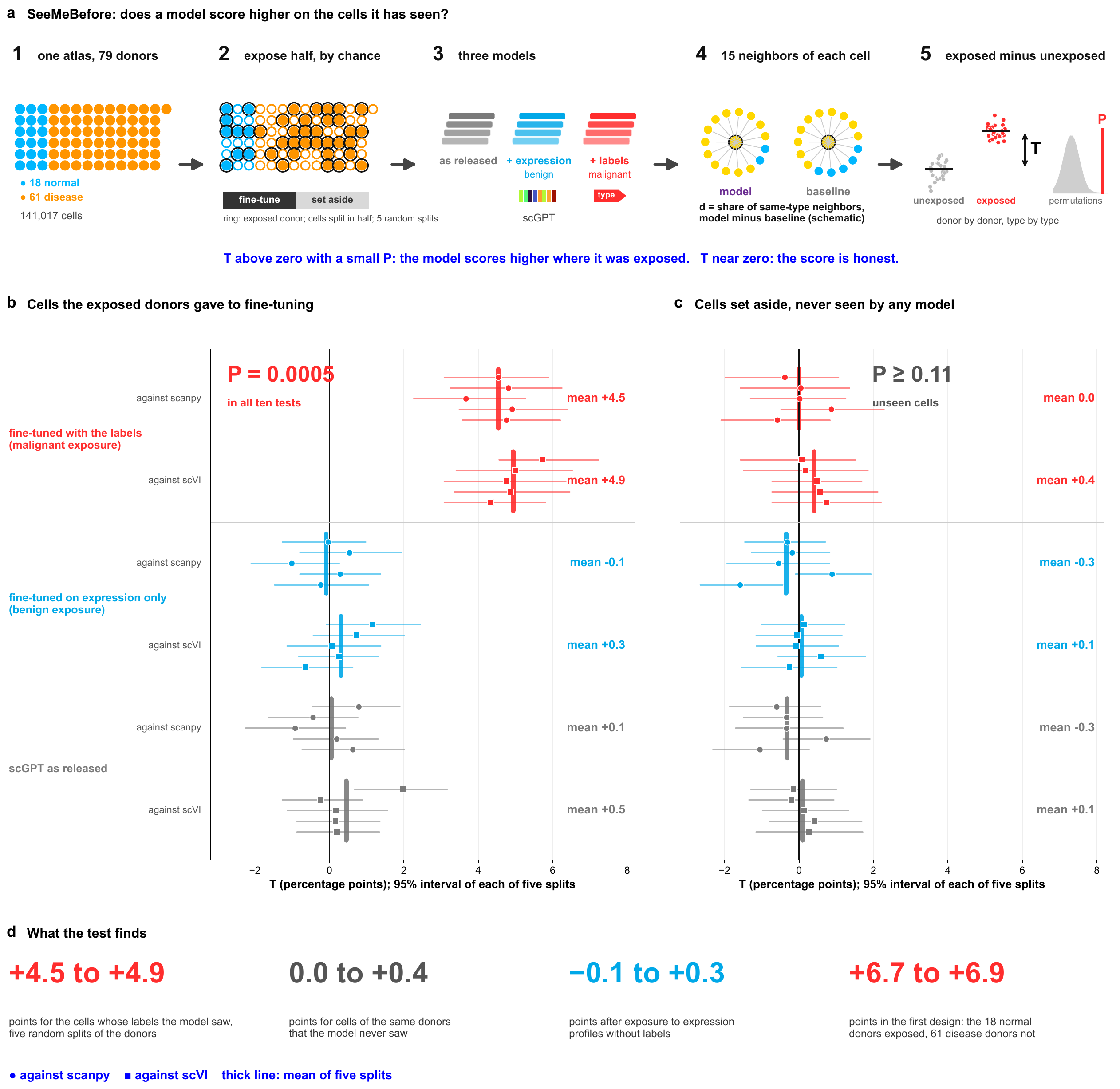}
\caption*{\textbf{Extended Data Fig. 3 $|$ SeeMeBefore detects exposure to labels and finds no gain from exposure to expression profiles.} \textbf{a}, Steps of the test. Exposure is assigned to donors at random, within normal and within disease donors, and half of all cells are set aside; scGPT is used as released, fine-tuned on the expression profiles of the exposed donors, or fine-tuned with their cell-state labels. \textbf{b}, $T$ on the cells that the exposed donors gave to fine-tuning, and on the same half of the cells of the other donors: five random splits of the 79 donors of the heart atlas (141,017 cells), each with its 95\% bootstrap interval; thick line, mean of the five splits. \textbf{c}, The same on the cells set aside, which no model saw. \textbf{d}, Ranges of the mean $T$ against the two baselines, and the result of the first design, in which the 18 normal donors were exposed and the 61 disease donors were not (Methods).}
\end{figure}
\clearpage
\begin{figure}[p]
\centering
\includegraphics[width=\textwidth,height=0.80\textheight,keepaspectratio]{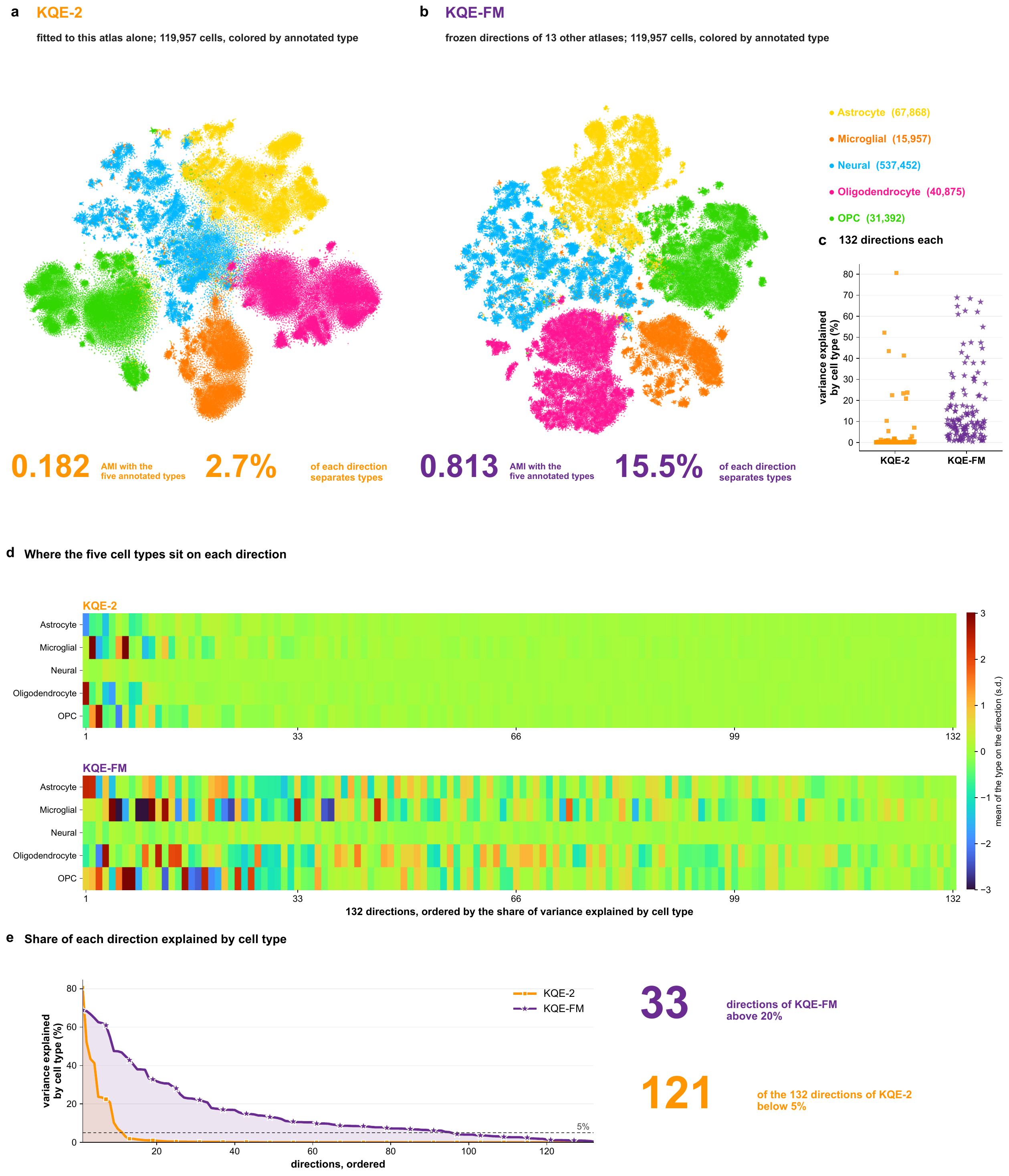}
\caption*{\textbf{Extended Data Fig. 4 $|$ On the developing cortex, the frozen directions of KQE-FM carry differences between cell types that the directions of KQE-2 lack.} Cell type explains 15.5\% of the variance of a KQE-FM direction on average, against 2.7\% for KQE-2. \textbf{a}, \textbf{b}, SR-tSNE maps of the same 119,957 cells, encoded from the 132 directions that KQE-2 fits to this atlas (\textbf{a}) and from the frozen directions of KQE-FM (\textbf{b}), colored by annotated type. AMI: clustering into five clusters (Supplementary Fig.~1a). \textbf{c}, Share of the variance of each direction explained by the annotated type; one point per direction. \textbf{d}, Mean of each type on each direction, in standard deviations. \textbf{e}, The shares of \textbf{c} in decreasing order.}
\end{figure}
\clearpage
\begin{figure}[p]
\centering
\includegraphics[width=\textwidth,height=0.80\textheight,keepaspectratio]{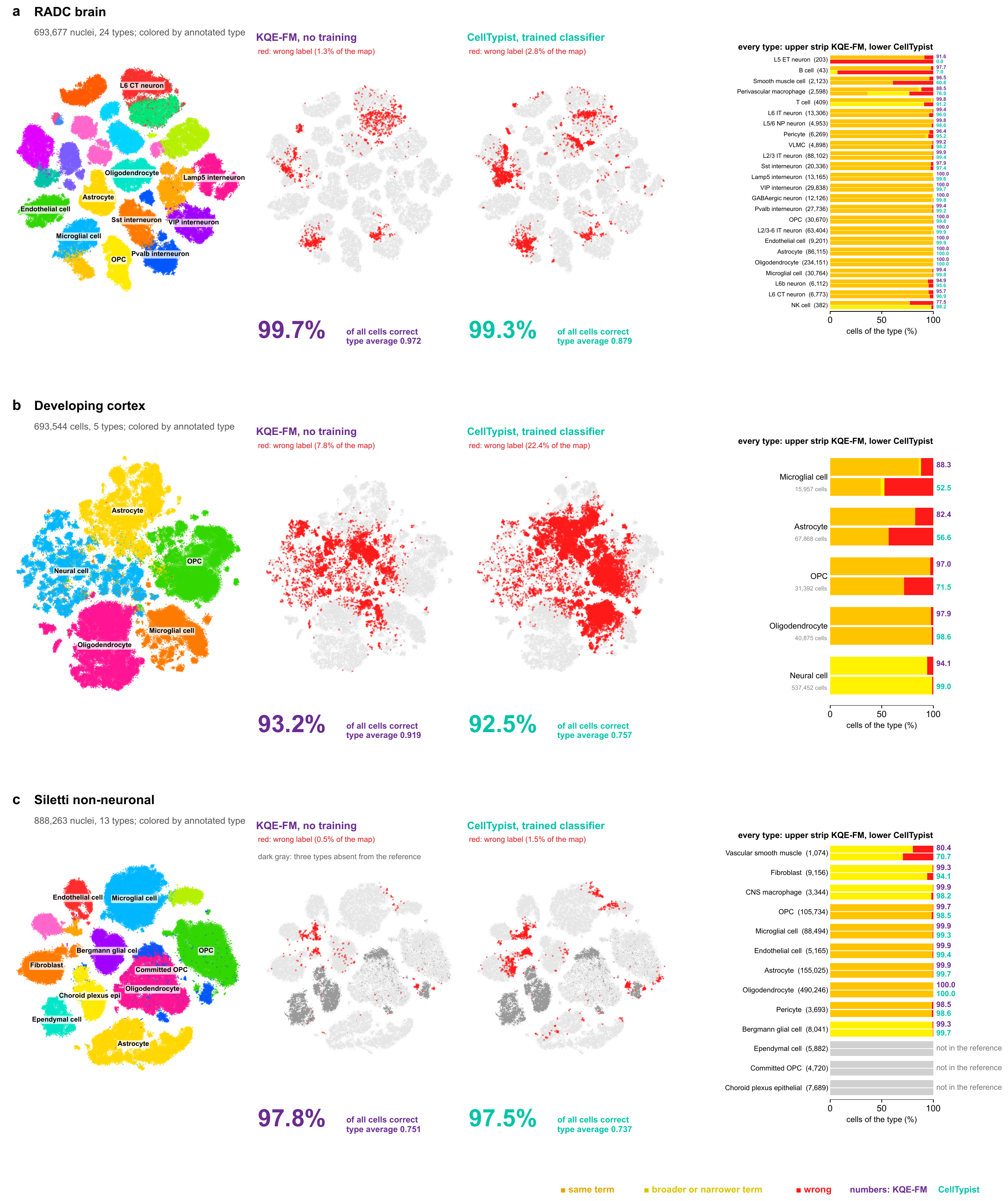}
\caption*{\textbf{Extended Data Fig. 5 $|$ Without training, KQE-FM labels cells more accurately than CellTypist, most clearly in rare cell types.} Accuracy is 99.7\% against 99.3\% on RADC, 93.2\% against 92.5\% on the developing cortex and 97.8\% against 97.5\% on the Siletti atlas. \textbf{a}--\textbf{c}, RADC, developing cortex and Siletti atlas. Left, SR-tSNE map of about 120,000 cells colored by annotated type (at most a fixed number of cells per type, so rare types are enlarged). Middle, the same map with the cells that KQE-FM and CellTypist label wrongly in red; percentages refer to all cells of the atlas (Supplementary Fig.~4a,b). Right, for every annotated type, the share of its cells labeled with the same term, a broader or narrower Cell Ontology term, or a wrong term; upper strip KQE-FM, lower strip CellTypist. Gray, types absent from the reference.}
\end{figure}
\clearpage

\clearpage
{\sffamily\bfseries\fontsize{13}{16}\selectfont Supplementary Information}\par\bigskip
\begin{figure}[p]
\centering
\includegraphics[width=\textwidth]{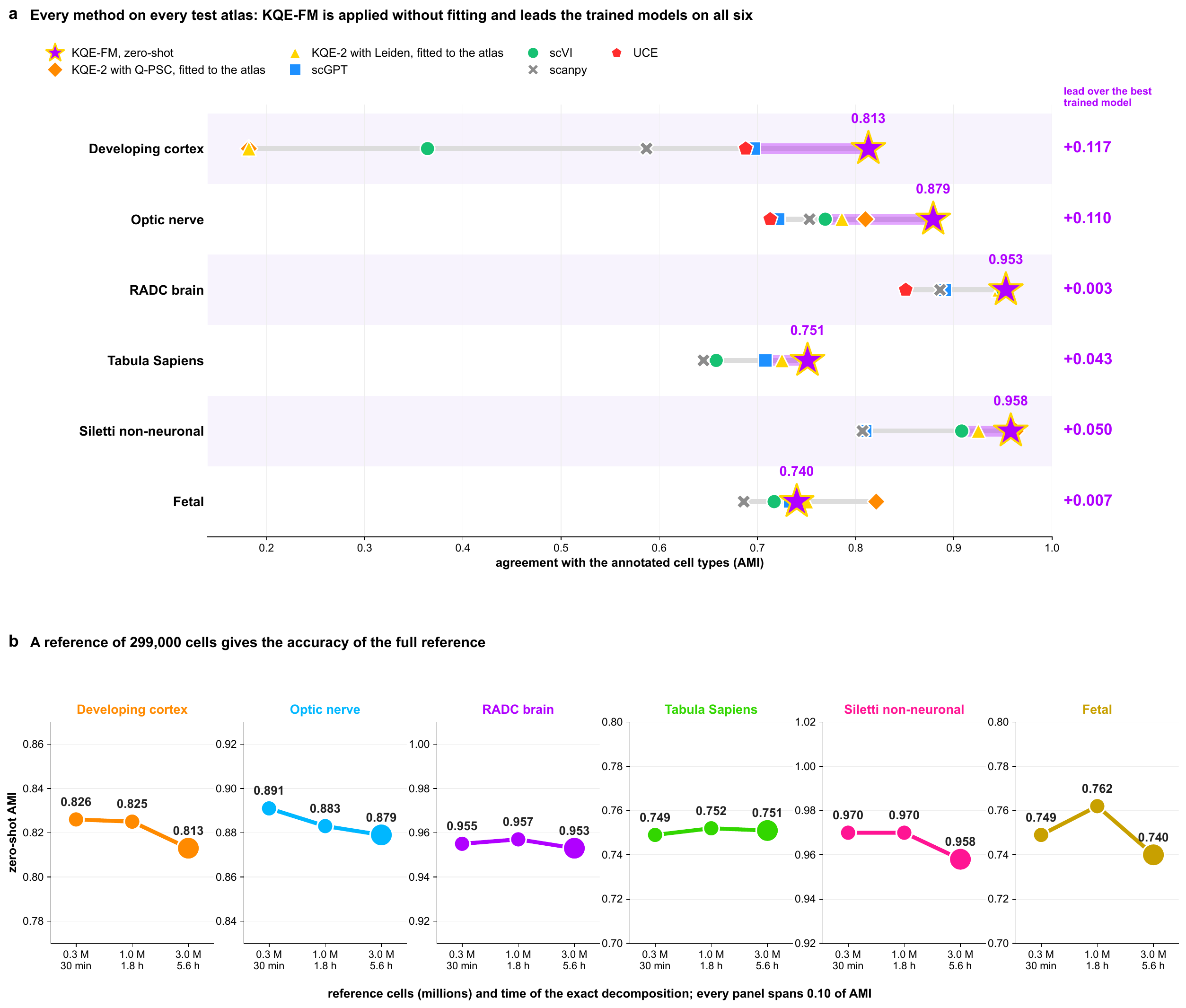}
\caption*{\textbf{Supplementary Fig. 1 $|$ Zero-shot clustering of six atlases outside the reference, and the size of the reference.} \textbf{a}, Adjusted mutual information (AMI) of every method at the annotated number of types (Leiden seed 0). KQE-FM, with quantum precision shrinkage clustering (Q-PSC), is fitted once and never refitted. The KQE-2, scGPT, scVI and scanpy values are from Table 1 of ref.~\cite{han2026kqe2}; UCE was run here with its four-layer weights on three atlases. On the developing cortex every method was scored again with one protocol at five clusters (Methods of the main text; means of three runs for scGPT and scVI and of two runs for UCE). KQE-2 with Q-PSC is not used on the Rush Alzheimer's Disease Center (RADC) brain atlas by the KQE-2 rule. Purple band and number at the right, margin of KQE-FM over the best of scGPT, scVI, scanpy and UCE. \textbf{b}, Zero-shot AMI (Q-PSC, Leiden seed 0) of KQE-FM built from 299,000, 1,001,000 and 2,990,000 reference cells drawn from the same 13 atlases, with the time of the exact decomposition on one server.}
\end{figure}

\begin{figure}[p]
\centering
\includegraphics[width=\textwidth]{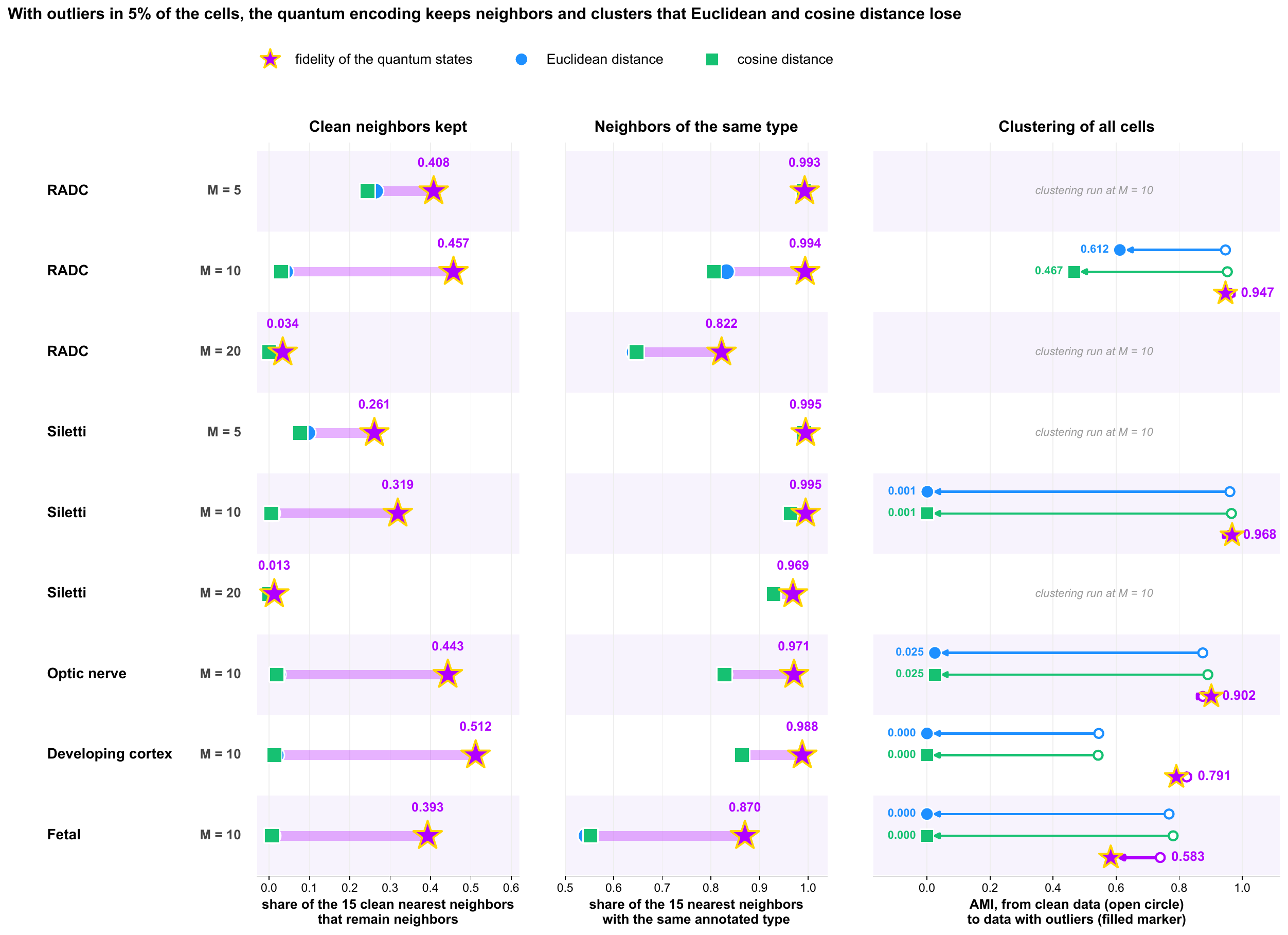}
\caption*{\textbf{Supplementary Fig. 2 $|$ Outlier test.} 5\% of the cells receive a shift of $\pm M$ standard deviations in one random direction of the frozen KQE-FM scores. The same scores are compared by Euclidean distance, by cosine distance and by the fidelity of the quantum states. Left, share of the 15 clean nearest neighbors of the shifted cells that remain neighbors. Middle, share of their 15 nearest neighbors with the same annotated type (clean: 0.994 on RADC, 0.996 on Siletti, 0.975 on the optic nerve, 0.989 on the developing cortex, 0.903 on the fetal atlas). Right, AMI of all cells (over-clustering and merging, seed 0) on clean data and with outliers at $M = 10$. Numbers on the left and middle panels, quantum encoding.}
\end{figure}

\begin{figure}[p]
\centering
\includegraphics[width=\textwidth]{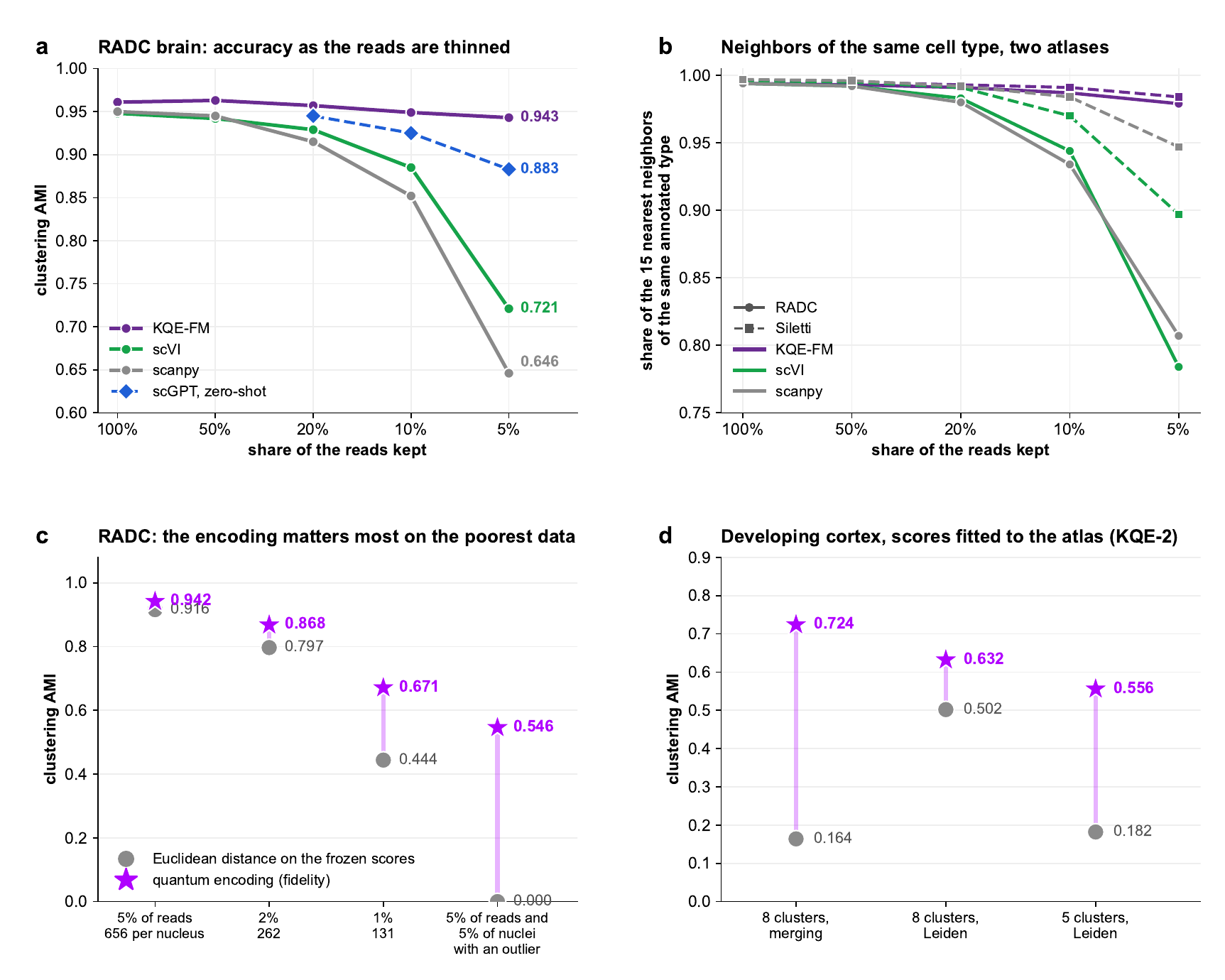}
\caption*{\textbf{Supplementary Fig. 3 $|$ KQE-FM under shallow sequencing.} The reads of every nucleus were thinned binomially to a share of the original reads, and the frozen KQE-FM model was applied without refitting. At 10\% and 5\% of the reads, the values of KQE-FM, scanpy and scVI are means of three thinning draws (seeds 0, 1 and 2); all other values are from one draw (seed 0). \textbf{a}, RADC brain (693,677 nuclei): clustering AMI (over-clustering and merging to the annotated number of types, seed 0) of KQE-FM, of scanpy and scVI refitted to the thinned counts, and of scGPT applied zero-shot at 20\%, 10\% and 5\% of the reads (656 reads per nucleus at 5\%). \textbf{b}, Share of the 15 exact nearest neighbors of a nucleus with the same annotated type, RADC and Siletti (888,263 nuclei; 261 reads per nucleus at 5\%). On RADC, this share for scGPT applied zero-shot was 0.987, 0.979 and 0.959 at 20\%, 10\% and 5\% of the reads. \textbf{c}, RADC, the same frozen scores compared by Euclidean distance and by the fidelity of the quantum states, with identical clustering: 5\%, 2\% and 1\% of the reads, and 5\% of the reads with 5\% of the nuclei given a shift of 10 standard deviations in one random direction. \textbf{d}, Developing cortex (693,544 cells), the 132 scores that KQE-2 fits to the atlas itself, clustered by Euclidean distance and by quantum fidelity at eight clusters (over-clustering and merging; Leiden) and at five clusters (Leiden).}
\end{figure}

\begin{figure}[p]
\centering
\includegraphics[width=\textwidth]{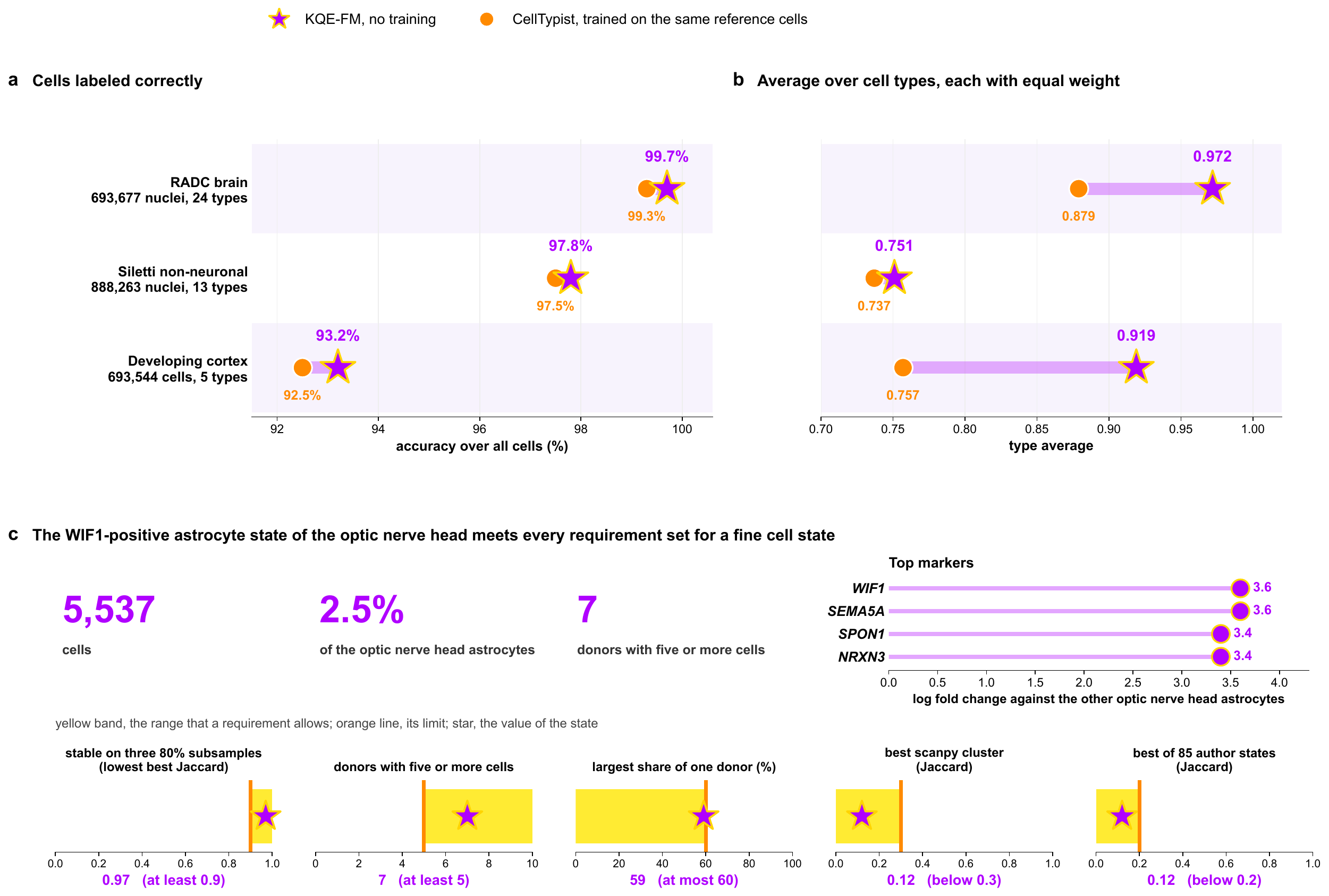}
\caption*{\textbf{Supplementary Fig. 4 $|$ Annotation transfer without training, and the rare state of the optic nerve.} \textbf{a}, \textbf{b}, Every cell of a test atlas labeled from the same 2,530,000 annotated reference cells: KQE-FM by a majority vote of the 15 nearest reference cells under the fidelity of their quantum states (no training); CellTypist by a logistic-regression classifier trained on these cells. A label is correct if it equals the annotation or is a broader or narrower Cell Ontology term of it. \textbf{a}, Accuracy over all cells. \textbf{b}, Type average: mean over annotated types, each with equal weight. \textbf{c}, The state found by KQE-FM without labels on the 813,508 nuclei of the 67 donors profiled at Baylor College of Medicine; the 16 donors of GSE236566 took no part. Share: fraction of the annotated parent type. Stability: lowest best Jaccard on three 80\% subsamples. scanpy, author states: best Jaccard of the scanpy clusters at the same resolution, and of the 85 author-annotated cell states. Markers: top genes against the rest of the parent type (Wilcoxon), with their log fold change.}
\end{figure}

\begin{figure}[p]
\centering
\includegraphics[width=\textwidth]{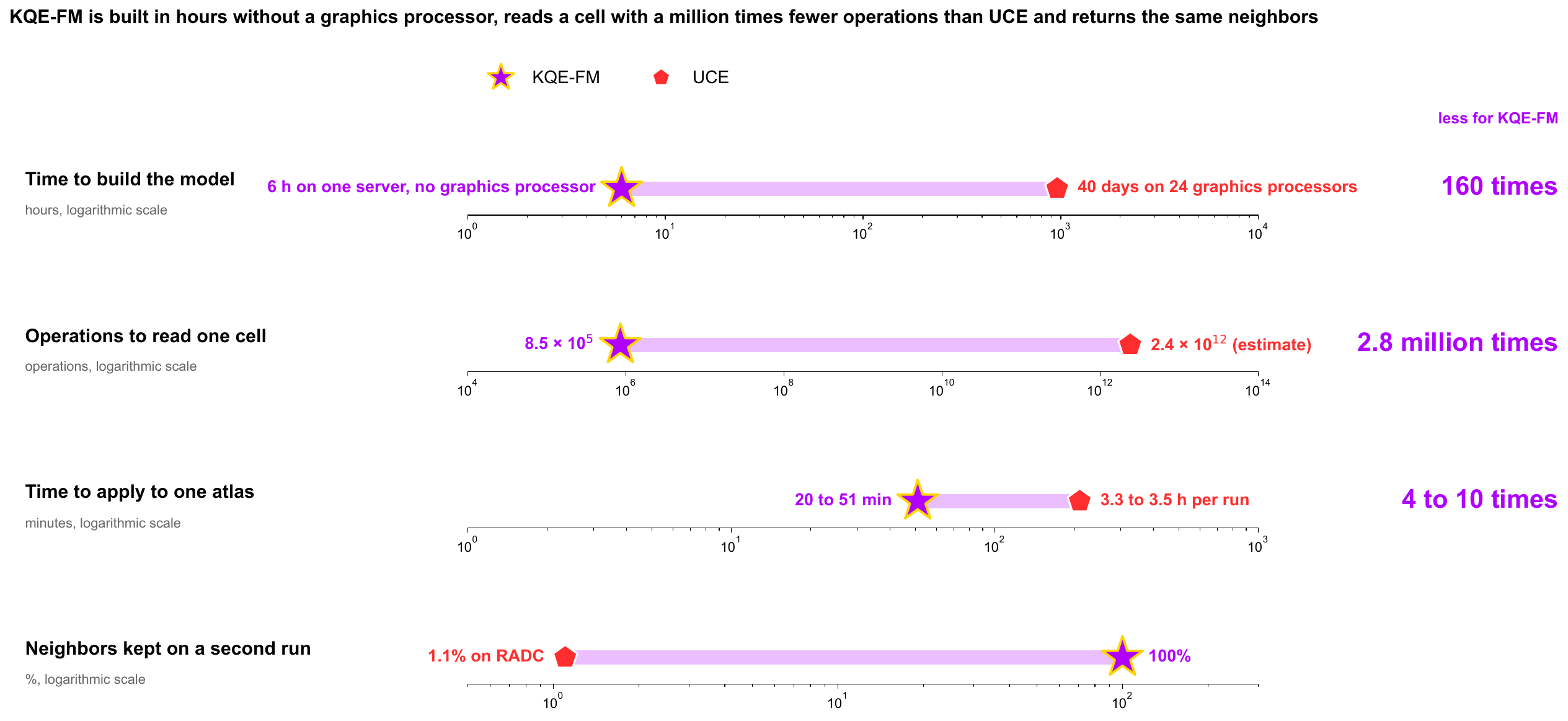}
\caption*{\textbf{Supplementary Fig. 5 $|$ Cost of KQE-FM and of UCE.} Measured on one server (40 CPU cores, 502 GB memory) for the reference of 2,990,000 cells and 59,330 genes (8.1 billion nonzero entries) and for test atlases of 0.69 to 1.14 million cells. Build: 26 min sampling and 5.6 h exact decomposition for KQE-FM; self-supervised training on 36 million cells for UCE \cite{rosen2023preprint}. Inference per cell: $\nu = 3{,}000$ detected genes for KQE-FM; 33 layers over 1,536 tokens of width 1,280 for UCE (our estimate from the cost of a transformer layer; Methods of the main text). Use per atlas: 2 to 8 min projection and 20 to 51 min including encoding and Q-PSC for KQE-FM; UCE on one graphics processor (RADC, developing cortex; four layers, batch 50). The KQE-FM model holds about 7.9 million numbers; the 33-layer weight file of UCE is 5.7 GB. UCE samples 1,024 genes per cell at every inference, and its two runs on RADC agreed at an adjusted Rand index (ARI) of 0.58 to 0.64.}
\end{figure}

\begin{table}[!htbp]
\centering\sffamily\footnotesize
\setlength{\tabcolsep}{3pt}
\caption*{\textbf{Supplementary Table 1 $|$ KQE-FM and related quantum or training-free representations.} Entries for other work are taken from each paper; ``not stated'' means the quantity is not given in the paper.}
\begin{tabular}{>{\raggedright\arraybackslash}p{2.3cm}>{\raggedright\arraybackslash}p{2.4cm}>{\raggedright\arraybackslash}p{2.4cm}>{\raggedright\arraybackslash}p{2.4cm}>{\raggedright\arraybackslash}p{2.4cm}>{\raggedright\arraybackslash}p{3.4cm}}
\topline
& \hd{qSimCells} \cite{romero2025} & \hd{Contrastive quantum encoder} \cite{zhukas2025} & \hd{Quantum autoencoder} \cite{zhuang2025} & \hd{scTOP} \cite{souza2026} & \hd{KQE-FM (this work)} \\
\midrule
\textbf{Quantum} & yes & yes & yes & no & \textbf{yes} \\
\textbf{Fitted once, reused} & no (angles set by hand) & yes (self-supervised) & yes (pretrained on peptides) & reference vectors; pipeline tuned per task & \textbf{yes (one exact decomposition, frozen)} \\
\textbf{Qubits} & 10 & 4 & 8 to 10 & n.a. & \textbf{132} \\
\textbf{Data} & simulated cells, 10 modeled genes & $4 \times 4$ binary images & 3 million peptide sequences; 7 classification sets & spermatogenesis, Tabula Sapiens 2.0, SARS-CoV-2 cells & \textbf{reference of 2.99 million cells and 59,330 genes; six test atlases of 0.69 to 1.14 million cells} \\
\textbf{Domain} & single cell (simulated) & images & peptides & single cell & \textbf{single-cell atlases} \\
\textbf{Hardware} & simulator and IBM Quantum processor & trapped-ion processor (seven ions) & numerical & classical & \textbf{exact on one server; IBM processor validation of the encoding} \cite{han2026kqe2} \\
\textbf{Same output on rerun} & sampled (one shot per simulated cell) & sampled (200 shots per circuit) & not stated & not stated & \textbf{bit for bit} \\
\botline
\end{tabular}
\end{table}

\begin{table}[!htbp]
\centering\sffamily\small
\caption*{\textbf{Supplementary Table 2 $|$ Test atlases.} All six atlases are outside the reference of KQE-FM. $^{a}$Annotated types in the scored cells, the number of clusters requested.}
\setlength{\tabcolsep}{14pt}
\begin{tabular}{lrr}
\topline
\hd{Atlas} & \hd{Cells} & \hd{Types$^{a}$} \\
\midrule
Developing cortex \cite{velmeshev2023} & 693,544 & 5 \\
Optic nerve \cite{opticnerve2025} & 959,629 & 52 \\
RADC brain \cite{lee2024radc} & 693,677 & 24 \\
Tabula Sapiens \cite{tabula2022} & 1,136,180 & 171 \\
Fetal \cite{cao2020} & 978,128 & 71 \\
Siletti non-neuronal \cite{siletti2023} & 888,263 & 13 \\
\botline
\end{tabular}
\end{table}

\begin{table}[!htbp]
\centering\sffamily\small
\setlength{\tabcolsep}{10pt}
\caption*{\textbf{Supplementary Table 3 $|$ Shallow sequencing.} Clustering AMI (over-clustering and merging, seed 0) and, in parentheses, the share of the 15 nearest neighbors with the same annotated type. KQE-FM: frozen model, quantum encoding. scanpy and scVI: refitted to the thinned counts. At 10\% and 5\%, means of three thinning draws; other rows, one draw.}
\begin{tabular}{llGcc}
\topline
\hd{Atlas} & \hd{Reads kept (per nucleus)} & \hd{KQE-FM} & \hd{scanpy} & \hd{scVI} \\
\midrule
RADC & 100\% & 0.961 (0.994) & 0.950 (0.994) & 0.948 (0.994) \\
RADC & 50\% (6,557) & 0.963 (0.993) & 0.945 (0.992) & 0.942 (0.992) \\
RADC & 20\% (2,623) & 0.957 (0.991) & 0.915 (0.980) & 0.929 (0.983) \\
RADC & 10\% (1,311) & 0.949 (0.987) & 0.852 (0.934) & 0.885 (0.944) \\
RADC & 5\% (656) & \textbf{0.943} (\textbf{0.979}) & 0.646 (0.807) & 0.721 (0.784) \\
\botline
\end{tabular}
\end{table}

\begin{table}[!htbp]
\centering\sffamily\small
\caption*{\textbf{Supplementary Table 4 $|$ Dataset identifiers.} The identifier of each atlas on CZ CELLxGENE Discover.}
\setlength{\tabcolsep}{14pt}
\begin{tabular}{lll}
\topline
\hd{Atlas} & \hd{Use} & \hd{Dataset identifier} \\
\midrule
AIDA blood & Reference & c838aec3-03ef-4398-b882-0e3912abfff0 \\
Bone marrow & Reference & 4568ebb2-468c-4381-9ce7-81cd97abcd22 \\
Developing brain & Reference & 13149914-ea03-4f01-8bf6-b793b667127b \\
Gut & Reference & 80a2c5b6-02e7-4fc0-9f12-179f5247c1bc \\
Heart & Reference & 65badd7a-9262-4fd1-9ce2-eb5dc0ca8039 \\
Lung (HLCA core) & Reference & 066943a2-fdac-4b29-b348-40cede398e4e \\
Ovarian cancer & Reference & b252b015-b488-4d5c-b16e-968c13e48a2c \\
Parkinson's disease & Reference & d3cb449b-c2b1-4b50-a7f1-21203535fe61 \\
PsychAD aging cohort & Reference & 4442d412-91cb-4261-acca-8adf5fa04c11 \\
PsychAD HBCC cohort & Reference & 5c97eeeb-7e52-44b3-b010-b832b1f5424c \\
Retina & Reference & d6505c89-c43d-4c28-8c4f-7351a5fd5528 \\
Thymus & Reference & 29244e1d-02e6-4133-b411-516ef7474638 \\
SEA-AD middle temporal gyrus & Reference & c2876b1b-06d8-4d96-a56b-5304f815b99a \\
Developing cortex & Test & 1a38e762-2465-418f-b81c-6a4bce261c34 \\
Optic nerve & Test & 3c364ffe-d599-44d5-a77f-6c5fd7038cf6 \\
RADC brain & Test & 5e57cd50-8e42-42d6-940d-5c1660d06864 \\
Tabula Sapiens & Test & 53d208b0-2cfd-4366-9866-c3c6114081bc \\
Fetal & Test & fa27492b-82ff-4ab7-ac61-0e2b184eee67 \\
Siletti non-neuronal & Test & b165f033-9dec-468a-9248-802fc6902a74 \\
\botline
\end{tabular}
\end{table}

\noindent{\sffamily\bfseries Supplementary Note 1 $|$ The merging step of Q-PSC}\par\smallskip
\noindent Q-PSC clusters the graph of the 15 nearest quantum states. Two cells $i$ and $j$ are joined if either is among the 15 nearest states of the other, and their edge has weight $F_{ij}$, the fidelity of their quantum states. Let $G$ be the weighted adjacency matrix of this graph and $k$ the number of clusters requested. Leiden (seed 0) first divides the graph into $\mathrm{round}(1.5k)$ clusters. Let $\Pi$ be the membership matrix, with $\Pi_{ia} = 1$ if cell $i$ is in cluster $a$ and $\Pi_{ia} = 0$ otherwise. The matrix $C = \Pi^{\top} G\, \Pi$ holds the summed fidelity $C_{ab}$ of the edges between clusters $a$ and $b$, and $v_a = \sum_{b} C_{ab}$ is the total weight of cluster $a$. Q-PSC merges the two distinct clusters $a$ and $b$ with the largest normalized connectivity
\begin{equation}
\frac{C_{ab}}{\sqrt{v_a v_b}}. \tag{S1}
\end{equation}
After a merge, the rows and the columns of the two clusters in $C$ are added, and the merged cluster has weight $v_a + v_b$. The step is repeated until $k$ clusters remain. No step draws a random number, so the same graph always gives the same clusters \cite{han2026kqe2}.
\par\bigskip
\clearpage
\noindent{\sffamily\bfseries Supplementary Note 2 $|$ Machine-checked proof of Proposition 1}\par\smallskip
\noindent We checked Proposition 1 of Methods in the proof assistant Lean 4 (version 4.37.0-rc1) with the Mathlib library (revision 31ce06e). The file below compiles without error. It contains no unproved step, and its theorems rest only on the three standard axioms of Lean and Mathlib. Each claim of the proposition corresponds to a theorem of the file:
\par\medskip
{\sffamily\small\renewcommand{\arraystretch}{1.25}
\noindent\begin{tabular}{@{}p{0.07\textwidth}p{0.60\textwidth}p{0.26\textwidth}@{}}
\toprule
Part & Statement checked & Lean theorem \\
\midrule
(a) & $\|x_i' - x_j\|^2 = \|x_i - x_j\|^2 + 2M(x_{iq} - x_{jq}) + M^2$ for a shift $M$ in direction $q$ & \texttt{sqDist\_shift} \\
(a) & For $M > \Delta/(2\gamma)$, the cell with the larger score in direction $q$ is the nearer one, for every pair of cells. The $K$ nearest neighbors are therefore the $K$ cells with the largest score & \texttt{euclid\_order}, \texttt{euclid\_neighbors} \\
(a) & A uniformly random set of $K$ of the other cells holds, on average, the share $(m_t - 1)/(m - 1)$ of cells of type $t$ & \texttt{expected\_share} \\
(b) & The squared chord between two unit Bloch vectors is at most 4 & \texttt{chordSq\_le\_four} \\
(b) & A shift of any size in one direction changes the squared distance between two cells by at most 4 & \texttt{blochDist\_change} \\
(b) & If the gap exceeds 8, the $K$ nearest neighbors do not change & \texttt{neighbors\_stable}, \texttt{quantum\_neighbors} \\
\bottomrule
\end{tabular}}
\par\medskip
\noindent The theorems hold for scores of any dimension and for any number of qubits, so they cover the 132 directions of KQE-FM. One step of the proof in Methods is used as stated and is not formalized: that exchangeable scores make the $K$ cells with the largest score a uniformly random subset of the other cells.
\par\medskip
\noindent{\sffamily\bfseries\small Prop1.lean}\par
\ifdefined\LUw\else\newlength{\LUw}\fi
\providecommand{\LU}[1]{\makebox[\LUw][c]{\ensuremath{#1}}}
{\fontsize{6.4}{7.9}\selectfont\ttfamily\settowidth{\LUw}{0}
\begin{alltt}
import Mathlib

/-!
Proposition 1 (one extreme value) of the KQE-FM paper, checked in Lean 4 with Mathlib.

Part (a), Euclidean distance.
  `sqDist_shift`        the identity  \LU{\|}x_i' - x_j\LU{\|}\LU{{}^2} = \LU{\|}x_i - x_j\LU{\|}\LU{{}^2} + 2M(x_iq - x_jq) + M\LU{{}^2}
  `euclid_order`        for M > \LU{\Delta}/(2\LU{\gamma}), the cell with the larger score in direction q
                        is the nearer one
  `euclid_neighbors`    the same for every pair of cells of an atlas
  `expected_share`      a uniformly random set of K cells drawn from the other cells
                        holds, on average, the share |A|/|S| of the cells of a given type
Part (b), quantum encoding.
  `chordSq_le_four`     the squared chord between two unit Bloch vectors is at most 4
  `blochDist_change`    a shift in one direction changes the squared distance of two
                        cells by at most 4
  `quantum_neighbors`   with a gap above 8, the neighbors of the shifted cell stay the same
-/


open Finset BigOperators

namespace KQEFM

/-! ### Part (a): Euclidean distance on the scores -/

/-- Squared Euclidean distance between two score vectors. -/
def sqDist \{d : \LU{\scriptstyle\mathbb{N}}\} (u v : Fin d \LU{\scriptstyle\rightarrow} \LU{\scriptstyle\mathbb{R}}) : \LU{\scriptstyle\mathbb{R}} := \LU{\Sigma} r, (u r - v r) ^ 2

/-- The score vector `x` with a shift `M` added in direction `q`. -/
def shift \{d : \LU{\scriptstyle\mathbb{N}}\} (x : Fin d \LU{\scriptstyle\rightarrow} \LU{\scriptstyle\mathbb{R}}) (q : Fin d) (M : \LU{\scriptstyle\mathbb{R}}) : Fin d \LU{\scriptstyle\rightarrow} \LU{\scriptstyle\mathbb{R}} :=
  Function.update x q (x q + M)

/-- The identity of the proof: a shift `M` in direction `q` changes the squared distance
by `2 M (x_iq - x_jq) + M\LU{{}^2}`. -/
theorem sqDist_shift \{d : \LU{\scriptstyle\mathbb{N}}\} (xi xj : Fin d \LU{\scriptstyle\rightarrow} \LU{\scriptstyle\mathbb{R}}) (q : Fin d) (M : \LU{\scriptstyle\mathbb{R}}) :
    sqDist (shift xi q M) xj = sqDist xi xj + 2 * M * (xi q - xj q) + M ^ 2 := by
  unfold sqDist shift
  have e1 := (Finset.add_sum_erase Finset.univ
    (fun r => (Function.update xi q (xi q + M) r - xj r) ^ 2) (Finset.mem_univ q)).symm
  have e2 := (Finset.add_sum_erase Finset.univ
    (fun r => (xi r - xj r) ^ 2) (Finset.mem_univ q)).symm
  have h1 : \LU{\Sigma} r \LU{\in} Finset.univ.erase q, (Function.update xi q (xi q + M) r - xj r) ^ 2
      = \LU{\Sigma} r \LU{\in} Finset.univ.erase q, (xi r - xj r) ^ 2 := by
    apply Finset.sum_congr rfl
    intro r hr
    rw [Function.update_of_ne (Finset.ne_of_mem_erase hr)]
  simp only [Function.update_self] at e1
  rw [e1, e2, h1]
  ring

/-- Part (a), one pair of cells. Let `\LU{\Delta} \LU{\geq} 0` bound the difference of the squared distances of
cells `j` and `j'` to cell `i`, and let the score of `j` in direction `q` exceed that of `j'` by
at least `\LU{\gamma} > 0`. Then for every shift `M > \LU{\Delta} / (2\LU{\gamma})`, cell `j` is nearer to the shifted cell
than cell `j'`, whatever the other directions say. -/
theorem euclid_order \{d : \LU{\scriptstyle\mathbb{N}}\} (xi xj xj' : Fin d \LU{\scriptstyle\rightarrow} \LU{\scriptstyle\mathbb{R}}) (q : Fin d) (M \LU{\gamma} \LU{\Delta} : \LU{\scriptstyle\mathbb{R}})
    (h\LU{\gamma} : 0 < \LU{\gamma}) (h\LU{\Delta}0 : 0 \LU{\leq} \LU{\Delta})
    (hgap : \LU{\gamma} \LU{\leq} xj q - xj' q)
    (h\LU{\Delta} : sqDist xi xj - sqDist xi xj' \LU{\leq} \LU{\Delta})
    (hM : \LU{\Delta} / (2 * \LU{\gamma}) < M) :
    sqDist (shift xi q M) xj < sqDist (shift xi q M) xj' := by
  rw [sqDist_shift, sqDist_shift]
  have h2\LU{\gamma} : (0 : \LU{\scriptstyle\mathbb{R}}) < 2 * \LU{\gamma} := by positivity
  have hM' : \LU{\Delta} < M * (2 * \LU{\gamma}) := (div_lt_iff\LU{{}_0} h2\LU{\gamma}).mp hM
  have hMpos : 0 < M := lt_of_le_of_lt (div_nonneg h\LU{\Delta}0 h2\LU{\gamma}.le) hM
  have hprod : M * \LU{\gamma} \LU{\leq} M * (xj q - xj' q) := mul_le_mul_of_nonneg_left hgap hMpos.le
  nlinarith [hprod, hM', h\LU{\Delta}]

/-- Part (a), a whole atlas. `x j` are the scores of cell `j`. If `\LU{\gamma} > 0` is at most every gap
between distinct scores in direction `q`, and `\LU{\Delta}` bounds every difference of squared distances
to cell `i`, then for `M > \LU{\Delta} / (2\LU{\gamma})` the cells are ranked by their score in direction `q` alone:
the `K` nearest neighbors of the shifted cell are the `K` cells with the largest score. -/
theorem euclid_neighbors \{\LU{\iota} : Type*\} \{d : \LU{\scriptstyle\mathbb{N}}\} (x : \LU{\iota} \LU{\scriptstyle\rightarrow} Fin d \LU{\scriptstyle\rightarrow} \LU{\scriptstyle\mathbb{R}}) (xi : Fin d \LU{\scriptstyle\rightarrow} \LU{\scriptstyle\mathbb{R}})
    (q : Fin d) (M \LU{\gamma} \LU{\Delta} : \LU{\scriptstyle\mathbb{R}}) (h\LU{\gamma} : 0 < \LU{\gamma}) (h\LU{\Delta}0 : 0 \LU{\leq} \LU{\Delta})
    (hgap : \LU{\forall} j j', x j' q < x j q \LU{\scriptstyle\rightarrow} \LU{\gamma} \LU{\leq} x j q - x j' q)
    (h\LU{\Delta} : \LU{\forall} j j', sqDist xi (x j) - sqDist xi (x j') \LU{\leq} \LU{\Delta})
    (hM : \LU{\Delta} / (2 * \LU{\gamma}) < M) :
    \LU{\forall} j j', x j' q < x j q \LU{\scriptstyle\rightarrow}
      sqDist (shift xi q M) (x j) < sqDist (shift xi q M) (x j') := by
  intro j j' hlt
  exact euclid_order xi (x j) (x j') q M \LU{\gamma} \LU{\Delta} h\LU{\gamma} h\LU{\Delta}0 (hgap j j' hlt) (h\LU{\Delta} j j') hM

/-! ### Part (a): the expected share of the type among the neighbors -/

/-- Among the sets of `K + 1` cells drawn from `S`, the number that contain a given cell `a`
is `C(|S| - 1, K)`. -/
theorem card_filter_mem_powersetCard \{\LU{\alpha} : Type*\} [DecidableEq \LU{\alpha}] (S : Finset \LU{\alpha}) (a : \LU{\alpha})
    (ha : a \LU{\in} S) (K : \LU{\scriptstyle\mathbb{N}}) :
    ((S.powersetCard (K + 1)).filter (fun T => a \LU{\in} T)).card = (S.card - 1).choose K := by
  have hS : S = insert a (S.erase a) := (Finset.insert_erase ha).symm
  have hna : a \LU{\notin} S.erase a := Finset.notMem_erase a S
  have hfilter : (S.powersetCard (K + 1)).filter (fun T => a \LU{\in} T)
      = ((S.erase a).powersetCard K).image (insert a) := by
    ext T
    simp only [Finset.mem_filter, Finset.mem_powersetCard, Finset.mem_image]
    constructor
    \LU{\cdot} rintro \LU{\langle}\LU{\langle}hTS, hTc\LU{\rangle}, haT\LU{\rangle}
      refine \LU{\langle}T.erase a, \LU{\langle}?_, ?_\LU{\rangle}, Finset.insert_erase haT\LU{\rangle}
      \LU{\cdot} exact Finset.erase_subset_erase a hTS
      \LU{\cdot} rw [Finset.card_erase_of_mem haT, hTc]; rfl
    \LU{\cdot} rintro \LU{\langle}U, \LU{\langle}hUS, hUc\LU{\rangle}, rfl\LU{\rangle}
      have haU : a \LU{\notin} U := fun h => hna (hUS h)
      refine \LU{\langle}\LU{\langle}?_, ?_\LU{\rangle}, Finset.mem_insert_self a U\LU{\rangle}
      \LU{\cdot} intro b hb
        rcases Finset.mem_insert.mp hb with rfl | hb
        \LU{\cdot} exact ha
        \LU{\cdot} exact Finset.mem_of_mem_erase (hUS hb)
      \LU{\cdot} rw [Finset.card_insert_of_notMem haU, hUc]
  rw [hfilter, Finset.card_image_of_injOn, Finset.card_powersetCard, Finset.card_erase_of_mem ha]
  intro U hU V hV hUV
  have haU : a \LU{\notin} U := fun h => hna ((Finset.mem_powersetCard.mp (Finset.mem_coe.mp hU)).1 h)
  have haV : a \LU{\notin} V := fun h => hna ((Finset.mem_powersetCard.mp (Finset.mem_coe.mp hV)).1 h)
  have := congrArg (fun W => W.erase a) hUV
  simpa [Finset.erase_insert haU, Finset.erase_insert haV] using this

/-- Summed over all sets `T` of `K + 1` cells drawn from `S`, the number of cells of `T` that
lie in `A` is `|A| \LU{\cdot} C(|S| - 1, K)`. -/
theorem sum_card_inter_powersetCard \{\LU{\alpha} : Type*\} [DecidableEq \LU{\alpha}] (S A : Finset \LU{\alpha})
    (hA : A \LU{\subseteq} S) (K : \LU{\scriptstyle\mathbb{N}}) :
    \LU{\Sigma} T \LU{\in} S.powersetCard (K + 1), (T \LU{\cap} A).card = A.card * (S.card - 1).choose K := by
  have h1 : \LU{\forall} T : Finset \LU{\alpha}, (T \LU{\cap} A).card = \LU{\Sigma} a \LU{\in} A, if a \LU{\in} T then 1 else 0 := by
    intro T
    rw [Finset.inter_comm, \LU{\scriptstyle\leftarrow} Finset.filter_mem_eq_inter, Finset.card_filter]
  simp_rw [h1]
  rw [Finset.sum_comm]
  have h2 : \LU{\forall} a \LU{\in} A, (\LU{\Sigma} T \LU{\in} S.powersetCard (K + 1), if a \LU{\in} T then 1 else 0)
      = (S.card - 1).choose K := by
    intro a haA
    rw [\LU{\scriptstyle\leftarrow} Finset.card_filter]
    exact card_filter_mem_powersetCard S a (hA haA) K
  rw [Finset.sum_congr rfl h2, Finset.sum_const, smul_eq_mul]

/-- Part (a), expected share. Let `S` be the other cells of the atlas and `A \LU{\subseteq} S` those of the
type of cell `i`. If the `K + 1` neighbors are a uniformly random subset of `S`, the expected
share of them that belong to `A` is `|A| / |S|`, the frequency of the type among the other
cells. With `|S| = m - 1` and `|A| = m_t - 1` this is `(m_t - 1) / (m - 1)`. -/
theorem expected_share \{\LU{\alpha} : Type*\} [DecidableEq \LU{\alpha}] (S A : Finset \LU{\alpha}) (hA : A \LU{\subseteq} S) (K : \LU{\scriptstyle\mathbb{N}})
    (hK : K + 1 \LU{\leq} S.card) :
    (\LU{\Sigma} T \LU{\in} S.powersetCard (K + 1), ((T \LU{\cap} A).card : \LU{\scriptstyle\mathbb{Q}}) / (K + 1))
        / ((S.powersetCard (K + 1)).card : \LU{\scriptstyle\mathbb{Q}})
      = (A.card : \LU{\scriptstyle\mathbb{Q}}) / (S.card : \LU{\scriptstyle\mathbb{Q}}) := by
  obtain \LU{\langle}n, hn\LU{\rangle} : \LU{\exists} n, S.card = n + 1 := \LU{\langle}S.card - 1, by omega\LU{\rangle}
  have hsum : (\LU{\Sigma} T \LU{\in} S.powersetCard (K + 1), ((T \LU{\cap} A).card : \LU{\scriptstyle\mathbb{Q}}))
      = (A.card : \LU{\scriptstyle\mathbb{Q}}) * (n.choose K : \LU{\scriptstyle\mathbb{Q}}) := by
    have h := sum_card_inter_powersetCard S A hA K
    rw [hn] at h
    simp only [Nat.add_sub_cancel] at h
    exact_mod_cast h
  have hchoose : ((n + 1).choose (K + 1) : \LU{\scriptstyle\mathbb{Q}}) * (K + 1) = (n + 1) * (n.choose K : \LU{\scriptstyle\mathbb{Q}}) := by
    have h := Nat.add_one_mul_choose_eq n K
    exact_mod_cast h.symm
  have hpos : (0 : \LU{\scriptstyle\mathbb{Q}}) < ((n + 1).choose (K + 1) : \LU{\scriptstyle\mathbb{Q}}) := by
    exact_mod_cast Nat.choose_pos (by omega : K + 1 \LU{\leq} n + 1)
  rw [\LU{\scriptstyle\leftarrow} Finset.sum_div, hsum, Finset.card_powersetCard, hn]
  have hK1 : (0 : \LU{\scriptstyle\mathbb{Q}}) < (K : \LU{\scriptstyle\mathbb{Q}}) + 1 := by positivity
  have hn1 : (0 : \LU{\scriptstyle\mathbb{Q}}) < (n : \LU{\scriptstyle\mathbb{Q}}) + 1 := by positivity
  push_cast
  rw [div_div, div_eq_div_iff (by positivity) (by positivity)]
  have : ((K : \LU{\scriptstyle\mathbb{Q}}) + 1) * ((n + 1).choose (K + 1) : \LU{\scriptstyle\mathbb{Q}}) = ((n : \LU{\scriptstyle\mathbb{Q}}) + 1) * (n.choose K : \LU{\scriptstyle\mathbb{Q}}) := by
    rw [mul_comm]; exact hchoose
  calc (A.card : \LU{\scriptstyle\mathbb{Q}}) * (n.choose K : \LU{\scriptstyle\mathbb{Q}}) * ((n : \LU{\scriptstyle\mathbb{Q}}) + 1)
      = (A.card : \LU{\scriptstyle\mathbb{Q}}) * (((n : \LU{\scriptstyle\mathbb{Q}}) + 1) * (n.choose K : \LU{\scriptstyle\mathbb{Q}})) := by ring
    _ = (A.card : \LU{\scriptstyle\mathbb{Q}}) * (((K : \LU{\scriptstyle\mathbb{Q}}) + 1) * ((n + 1).choose (K + 1) : \LU{\scriptstyle\mathbb{Q}})) := by rw [this]

/-! ### Part (b): the quantum encoding -/

/-- Squared chord length between two Bloch vectors. -/
def chordSq (u v : Fin 3 \LU{\scriptstyle\rightarrow} \LU{\scriptstyle\mathbb{R}}) : \LU{\scriptstyle\mathbb{R}} := \LU{\Sigma} c, (u c - v c) ^ 2

theorem chordSq_nonneg (u v : Fin 3 \LU{\scriptstyle\rightarrow} \LU{\scriptstyle\mathbb{R}}) : 0 \LU{\leq} chordSq u v :=
  Finset.sum_nonneg (fun c _ => sq_nonneg (u c - v c))

/-- Two unit Bloch vectors are at most a chord of length 2 apart: the squared chord is at most 4. -/
theorem chordSq_le_four (u v : Fin 3 \LU{\scriptstyle\rightarrow} \LU{\scriptstyle\mathbb{R}}) (hu : \LU{\Sigma} c, u c ^ 2 = 1) (hv : \LU{\Sigma} c, v c ^ 2 = 1) :
    chordSq u v \LU{\leq} 4 := by
  unfold chordSq
  calc \LU{\Sigma} c, (u c - v c) ^ 2 \LU{\leq} \LU{\Sigma} c, (2 * u c ^ 2 + 2 * v c ^ 2) :=
        Finset.sum_le_sum (fun c _ => by nlinarith [sq_nonneg (u c + v c)])
    _ = 4 := by
        rw [Finset.sum_add_distrib, \LU{\scriptstyle\leftarrow} Finset.mul_sum, \LU{\scriptstyle\leftarrow} Finset.mul_sum, hu, hv]; norm_num

/-- Squared distance between the Bloch vectors of two cells encoded on `L` qubits. -/
def blochDist \{L : \LU{\scriptstyle\mathbb{N}}\} (r r' : Fin L \LU{\scriptstyle\rightarrow} Fin 3 \LU{\scriptstyle\rightarrow} \LU{\scriptstyle\mathbb{R}}) : \LU{\scriptstyle\mathbb{R}} := \LU{\Sigma} q, chordSq (r q) (r' q)

/-- Part (b), first claim. A shift of any size in direction `q` changes only the Bloch vector of
qubit `q`, so the squared distance between cell `i` and any cell `j` changes by at most 4. -/
theorem blochDist_change \{L : \LU{\scriptstyle\mathbb{N}}\} (ri ri' rj : Fin L \LU{\scriptstyle\rightarrow} Fin 3 \LU{\scriptstyle\rightarrow} \LU{\scriptstyle\mathbb{R}}) (q : Fin L)
    (hsame : \LU{\forall} q', q' \LU{\neq} q \LU{\scriptstyle\rightarrow} ri' q' = ri q')
    (hi : \LU{\Sigma} c, ri q c ^ 2 = 1) (hi' : \LU{\Sigma} c, ri' q c ^ 2 = 1) (hj : \LU{\Sigma} c, rj q c ^ 2 = 1) :
    |blochDist ri' rj - blochDist ri rj| \LU{\leq} 4 := by
  unfold blochDist
  have e1 := (Finset.add_sum_erase Finset.univ
    (fun q' => chordSq (ri' q') (rj q')) (Finset.mem_univ q)).symm
  have e2 := (Finset.add_sum_erase Finset.univ
    (fun q' => chordSq (ri q') (rj q')) (Finset.mem_univ q)).symm
  have h1 : \LU{\Sigma} q' \LU{\in} Finset.univ.erase q, chordSq (ri' q') (rj q')
      = \LU{\Sigma} q' \LU{\in} Finset.univ.erase q, chordSq (ri q') (rj q') := by
    apply Finset.sum_congr rfl
    intro q' hq'
    rw [hsame q' (Finset.ne_of_mem_erase hq')]
  rw [e1, e2, h1]
  have a1 := chordSq_nonneg (ri' q) (rj q)
  have a2 := chordSq_le_four (ri' q) (rj q) hi' hj
  have b1 := chordSq_nonneg (ri q) (rj q)
  have b2 := chordSq_le_four (ri q) (rj q) hi hj
  rw [abs_le]
  constructor <;> linarith

/-- Part (b), second claim. `D j` and `D' j` are the squared distances from cell `i` to cell `j`
before and after the shift. If every distance changes by at most 4, and before the shift every
cell outside the neighbor set `N` is farther than every neighbor by more than 8, then after the
shift every neighbor is still nearer than every cell outside `N`: the neighbors do not change. -/
theorem neighbors_stable \{\LU{\iota} : Type*\} (D D' : \LU{\iota} \LU{\scriptstyle\rightarrow} \LU{\scriptstyle\mathbb{R}}) (N : Set \LU{\iota})
    (hchange : \LU{\forall} j, |D' j - D j| \LU{\leq} 4)
    (hgap : \LU{\forall} a \LU{\in} N, \LU{\forall} b \LU{\notin} N, D a + 8 < D b) :
    \LU{\forall} a \LU{\in} N, \LU{\forall} b \LU{\notin} N, D' a < D' b := by
  intro a ha b hb
  have h1 := abs_le.mp (hchange a)
  have h2 := abs_le.mp (hchange b)
  have h3 := hgap a ha b hb
  linarith [h1.2, h2.1]

/-- Part (b), the full statement. `r j` are the unit Bloch vectors of cell `j`; `ri` and `ri'`
are those of cell `i` before and after a shift in direction `q`, of any size. If the squared
distance from cell `i` to every cell outside its neighbor set `N` exceeds that to every neighbor
by more than 8, the neighbors of cell `i` do not change. -/
theorem quantum_neighbors \{\LU{\iota} : Type*\} \{L : \LU{\scriptstyle\mathbb{N}}\} (r : \LU{\iota} \LU{\scriptstyle\rightarrow} Fin L \LU{\scriptstyle\rightarrow} Fin 3 \LU{\scriptstyle\rightarrow} \LU{\scriptstyle\mathbb{R}})
    (ri ri' : Fin L \LU{\scriptstyle\rightarrow} Fin 3 \LU{\scriptstyle\rightarrow} \LU{\scriptstyle\mathbb{R}}) (q : Fin L) (N : Set \LU{\iota})
    (hsame : \LU{\forall} q', q' \LU{\neq} q \LU{\scriptstyle\rightarrow} ri' q' = ri q')
    (hi : \LU{\Sigma} c, ri q c ^ 2 = 1) (hi' : \LU{\Sigma} c, ri' q c ^ 2 = 1)
    (hr : \LU{\forall} j, \LU{\Sigma} c, r j q c ^ 2 = 1)
    (hgap : \LU{\forall} a \LU{\in} N, \LU{\forall} b \LU{\notin} N, blochDist ri (r a) + 8 < blochDist ri (r b)) :
    \LU{\forall} a \LU{\in} N, \LU{\forall} b \LU{\notin} N, blochDist ri' (r a) < blochDist ri' (r b) :=
  neighbors_stable (fun j => blochDist ri (r j)) (fun j => blochDist ri' (r j)) N
    (fun j => blochDist_change ri ri' (r j) q hsame hi hi' (hr j)) hgap

end KQEFM
\end{alltt}}
\par\bigskip
\end{document}